\documentclass{article}
\usepackage[main, final]{neurips_2026}

\usepackage[utf8]{inputenc} % allow utf-8 input
\usepackage[T1]{fontenc}    % use 8-bit T1 fonts
\usepackage{hyperref}       % hyperlinks
\usepackage{url}            % simple URL typesetting
\usepackage{booktabs}       % professional-quality tables
\usepackage{amsfonts}       % blackboard math symbols
\usepackage{nicefrac}       % compact symbols for 1/2, etc.
\usepackage{microtype}      % microtypography
\usepackage{xcolor}         % colors

\usepackage{amsmath}
\usepackage{amsthm}
\usepackage{thm-restate}
\usepackage{caption}
\usepackage{subcaption}
\usepackage{enumitem}
\usepackage{longtable}
\usepackage{wrapfig}
\theoremstyle{definition}
\newtheorem{definition}{Definition}[section]
\newtheorem{lemma}{Lemma}[section]

\theoremstyle{remark}

\newcommand{\aut}{\mathrm{Aut}}

\usepackage[most]{tcolorbox}
\usepackage{array}
\usepackage{xcolor}

\newtcolorbox{comparebox}{
  colback=blue!4!white,
  colframe=blue!70!black,
  boxrule=1pt,
  arc=4pt,
  left=10pt,
  right=10pt,
  top=8pt,
  bottom=8pt
}

\usepackage{tikz}
\usepackage{graphicx}
\usepackage{booktabs}
\usepackage{amsmath,amssymb}
\usepackage{array}
\usepackage{xcolor}
\usepackage{colortbl}
\usepackage{makecell}
\usepackage{hyperref}
\hypersetup{
    colorlinks=true,       % removes the boxes and colors the text
    linkcolor=blue,        % color of internal links (equations, figures)
    citecolor=blue,        % color of bibliographical citations
    filecolor=magenta,     % color of file links
    urlcolor=cyan          % color of external links
}

\tikzset{
 vn/.style={
  circle, draw=black, fill=white,
  inner sep=1pt, minimum size=10pt, line width=0.75pt,
  font=\tiny
},
  vn-hub/.style={
    circle, draw=black, fill=white,
    inner sep=0pt, minimum size=6pt, line width=1.2pt},
  vn-iso/.style={
    circle, draw=black!22, fill=white,
    inner sep=0pt, minimum size=6pt, line width=0.45pt},
  ed/.style={draw=black, line width=0.80pt},
  ed-rm/.style={draw=black!22, line width=0.55pt, dashed,
                dash pattern=on 2.5pt off 2pt},
}

\newcommand{\barbellnodes}{%
    \foreach \i/\x/\y in {%
        0/0/0,%
        1/0.6/0.65,%
        2/1.2/0,%
        3/0.6/-0.65,%
        4/1.9/0,%
        5/2.5/0.65,%
        6/3.1/0,%
        7/2.5/-0.65%
    }{%
        \node[vertex] (v\i) at (\x,\y) {};
    }%
}

\newcolumntype{C}[1]{>{\centering\arraybackslash}m{#1}}
\newcolumntype{L}[1]{>{\raggedright\arraybackslash}m{#1}}
 
\definecolor{failbg}{rgb}{0.99, 0.91, 0.91}
\definecolor{rowgreen}{rgb}{0.88, 0.93, 0.88}
 \definecolor{sourceblue}{HTML}{00A6D6}
\definecolor{neighborgreen}{HTML}{00A6D6}
\definecolor{outsideorange}{HTML}{CC6600}
\definecolor{outsidepurple}{HTML}{C62828}
\newcommand{\NIA}{\mathcal{N}(A)}

\title{Noisy isomorphism: Robust expressivity of\\ graph neural networks}

\author{%
  Ning Zhang \\
  Department of Statistics\\
  University of Oxford\\
  \And
  Mihai Cucuringu \\
  Department of Mathematics\\
  UCLA
  \And
  Xiaowen Dong \\
  Department of Engineering Science\\
  University of Oxford
}

\begin{document}

\maketitle

\begin{abstract}
    The expressivity of graph neural networks (GNNs) is predominantly studied through the lens of graph isomorphism test,  which characterizes their ability to distinguish non-isomorphic graphs.  One main limitation of this classical view on graph isomorphism test is that it says little about whether these distinctions remain reliable under noise. In practice, real-world graphs are often corrupted by noise, and even small structural changes can substantially distort learned representations. We therefore introduce {\em noisy isomorphism}, a generalization of exact graph isomorphism that characterizes a neighborhood of noisy copies for which the underlying node correspondence remains recoverable.
    We extend this idea from graph space to GNN representation space, formulating robust expressivity for both node-level and graph-level representations by requiring them to preserve the structural distinctions captured by noisy isomorphism.  We derive sufficient conditions for robust expressivity based on representation separation and perturbation sensitivity, highlighting how their interplay determines whether discriminative power can be preserved under noise.   Experiments on noisy graphs further support this perspective, showing that GNNs can retain discriminability on clean graphs while becoming increasingly vulnerable to structural perturbations as representation margins shrink.
\end{abstract}

\section{Introduction}

Graph neural networks (GNNs) have emerged as one of the most popular architectures for machine learning with graph-structured data, with applications in molecular property prediction, social network analysis, and combinatorial optimization.  
Central to their success is their capability of encoding graph-structured data into continuous vector representations for further downstream tasks.
The effectiveness of the GNN representation is fundamentally governed by its \textit{expressivity}, i.e., the ability to distinguish between distinct graph structures.
A rich line of research has characterized GNN expressivity through the lens of graph isomorphism tests, where discriminative power is measured by a model's ability to map non-isomorphic graphs differently.
In particular, \cite{xu2018powerful, morris2019weisfeiler} proved that message-passing neural networks (MPNNs), a particular form of GNNs, are bounded in discriminative power by the Weisfeiler-Leman (WL) test. 
Subsequent work has pushed beyond this barrier, such as using higher-order tensor methods \cite{maron2019provably} and homomorphism-count \cite{zhang_beyond_2024}.

\begin{figure}[t]
\centering
\begin{tikzpicture}[
    font=\small,
    vertex/.style={
        circle, draw=black, fill=white,
        inner sep=0pt, minimum size=3pt
    },
    edge/.style={
        draw=black, line width=0.5pt
    },
    deleted/.style={
        red!80!black, dashed, line width=0.7pt
    },
    point/.style={
        circle, inner sep=0pt,
        minimum size=3.5pt
    },
    source/.style={
        point, fill=sourceblue,
        minimum size=5pt
    },
    axis/.style={
        black!80, line width=0.6pt
    },
    graphlabel/.style={
        font=\small,
        inner sep=2pt
    },
    spacelabel/.style={
        font=\normalsize,
        fill=black!6,
        rounded corners=3pt,
        inner xsep=7pt,
        inner ysep=4pt,
        minimum width=2.3cm,
        align=center
    },
    gnnarrow/.style={
        ->, black!70,
        line width=0.7pt
    }
]

% ========================================
% Projection of the neighborhood
% ========================================

\path[fill=sourceblue!4]
    (2.55,2.7)
    .. controls (2.55,2.0) and (2.65,1.6)
    .. (2.75,1.0)
    -- (5.0,1.0)
    .. controls (6.0,1.6) and (6.35,2.1)
    .. (6.6,2.6)
    -- cycle;

\draw[dashed,sourceblue!60]
    (2.55,2.7)
    .. controls (2.55,2.0) and (2.65,1.6)
    .. (2.75,1.0);

\draw[dashed,sourceblue!60]
    (6.6,2.6)
    .. controls (6.35,2.1) and (6.0,1.6)
    .. (5.0,1.0);

% ========================================
% Graph space and GNN mappings
% ========================================

\node[spacelabel,anchor=west]
    (graphspace) at (0,3.45)
    {\textbf{\textit{graph space}}};

% Shared branch from graph space
\draw[black!70,line width=0.7pt]
    ([xshift=4mm]graphspace.south west)
    -- (0.4,-0.25);

% GNN 1
\draw[gnnarrow]
    (0.4,1.0)
    -- node[above] {{GNN\textsubscript{1}}}
    (2.2,1.0);

% GNN 2
\draw[gnnarrow]
    (0.4,-0.25)
    -- node[above] {{GNN\textsubscript{2}}}
    (2.2,-0.25);

% ========================================
% Noisy-isomorphic neighborhood
% ========================================

\draw[
    fill=sourceblue!7,
    draw=sourceblue,
    line width=0.7pt
]
    (2.55,2.7)
    .. controls (2.35,3.15) and (2.25,4.0)
    .. (2.8,4.3)
    .. controls (3.35,4.65) and (3.9,4.35)
    .. (4.45,4.45)
    .. controls (5.1,4.65) and (5.85,4.35)
    .. (6.25,3.95)
    .. controls (6.65,3.55) and (6.95,2.95)
    .. (6.6,2.6)
    .. controls (6.25,2.15) and (5.55,2.05)
    .. (4.95,2.2)
    .. controls (4.35,2.3) and (3.95,2.65)
    .. (3.3,2.45)
    .. controls (2.95,2.35) and (2.65,2.5)
    .. (2.55,2.7)
    -- cycle;

\node[text=sourceblue] at (4.7,4.8)
    {noisy-isomorphic neighborhood of $A$};

% ========================================
% Graph A
% ========================================

\begin{scope}[
    shift={(2.65,3.45)},
    scale=0.58,
    name prefix=A-
]
    \barbellnodes

    \foreach \i/\j in {%
        0/1,0/2,0/3,1/2,1/3,2/3,%
        4/5,4/6,4/7,5/6,5/7,6/7,2/4%
    }{
        \draw[edge] (v\i)--(v\j);
    }

    \node[graphlabel,text=sourceblue]
        at (1.55,-1.05) {$A$};
\end{scope}

% ========================================
% Graph A'
% ========================================

\begin{scope}[
    shift={(4.65,3.05)},
    scale=0.58,
    name prefix=Ap-
]
    \barbellnodes

    \foreach \i/\j in {%
        0/1,0/2,0/3,1/2,1/3,2/3,%
        4/5,4/6,4/7,5/6,6/7,2/4%
    }{
        \draw[edge] (v\i)--(v\j);
    }

    \draw[deleted] (v5)--(v7);

    \node[graphlabel,text=neighborgreen]
        at (1.55,-1.05) {$A'$};
\end{scope}

% ========================================
% Graph B
% ========================================

\begin{scope}[
    shift={(7.3,3.85)},
    scale=0.58,
    name prefix=B-
]
    \barbellnodes

    \foreach \i/\j in {%
        0/1,0/2,0/3,1/2,1/3,2/3,%
        4/5,4/6,4/7,5/6,5/7,6/7%
    }{
        \draw[edge] (v\i)--(v\j);
    }

    \draw[deleted] (v2)--(v4);

    \node[graphlabel,text=outsideorange]
        at (1.55,-1.05) {$B$};
\end{scope}

% ========================================
% Graph C
% ========================================

\begin{scope}[
    shift={(9.5,2.5)},
    scale=0.58,
    name prefix=C-
]
    \barbellnodes

    \foreach \i/\j in {%
        0/1,0/2,0/5,%
        1/2,1/3,2/3,2/7,3/6,%
        4/5,4/6,5/7%
    }{
        \draw[edge] (v\i)--(v\j);
    }
    \draw[deleted] (v2)--(v4);
    \draw[deleted] (v0)--(v3);

    \node[graphlabel,text=outsidepurple]
        at (1.55,-1.05) {$C$};
\end{scope}

% ========================================
% GNN 1: Robustly expressive representation
% ========================================

% Image of the noisy-isomorphic neighborhood
\fill[sourceblue!18,rounded corners=2pt]
    (2.75,0.88) rectangle (5.0,1.12);

% Representation axis
\draw[axis] (2.3,1.0)--(11,1.0);

% Representation of A
\node[source] at (3.55,1.0) {};
\node[graphlabel,below=2pt,text=sourceblue]
    at (3.55,1.0) {$A$};

% Representation of A'
\node[point,fill=neighborgreen]
    at (4.3,1.0) {};
\node[graphlabel,below=2pt,text=neighborgreen]
    at (4.3,1.0) {$A'$};

% Representation of B
\node[point,fill=outsideorange]
    at (8.45,1.0) {};
\node[graphlabel,below=2pt,text=outsideorange]
    at (8.45,1.0) {$B$};

% Representation of C
\node[point,fill=outsidepurple]
    at (10.75,1.0) {};
\node[graphlabel,below=2pt,text=outsidepurple]
    at (10.75,1.0) {$C$};

% Separation margin
% \draw[line width=0.6pt]
%     (5.9,1.25)--(5.9,1.4)
%     --(8.45,1.4)--(8.45,1.25);

% \node[above]
%     at (7.175,1.4) {Separation margin};

% Properties of GNN 1
\node[anchor=west,align=left]
    at (11,1.0)
    {{robustly expressive}};

% ========================================
% GNN 2: Non-robust representation
% ========================================

% Representation axis
\draw[axis] (2.3,-0.25)--(11,-0.25);

% Representation of A
\node[source] at (3.55,-0.25) {};
\node[graphlabel,below=2pt,text=sourceblue]
    at (3.55,-0.25) {$A$};

% Representation of B
\node[point,fill=outsideorange]
    at (7,-0.25) {};
\node[graphlabel,below=2pt,text=outsideorange]
    at (7,-0.25) {$B$};

% Representation of C
\node[point,fill=outsidepurple]
    at (4.3,-0.25) {};
\node[graphlabel,below=2pt,text=outsidepurple]
    at (4.3,-0.25) {$C$};

% Representation of A'
\node[point,fill=neighborgreen]
    at (10.0,-0.25) {};
\node[graphlabel,below=2pt,text=neighborgreen]
    at (10.0,-0.25) {$A'$};

% Properties of GNN 2
\node[anchor=west,align=left]
    at (11.1,-0.25)
    {expressive};

% ========================================
% Shared representation-space label
% ========================================

\node[spacelabel,anchor=center]
    at (7.1,-1.15)
    {\textbf{\textit{representation space}}};

\end{tikzpicture}

\caption{
Both GNNs are discriminative, mapping non-isomorphic
graphs to distinct representations.
Only {GNN\textsubscript{1}} preserves the proximity of noisy-isomorphic neighborhood of the source graph $A$ while maintaining a separation margin from other graphs.
}
\vspace{-20pt}
\label{fig:motivating_example}
\end{figure}
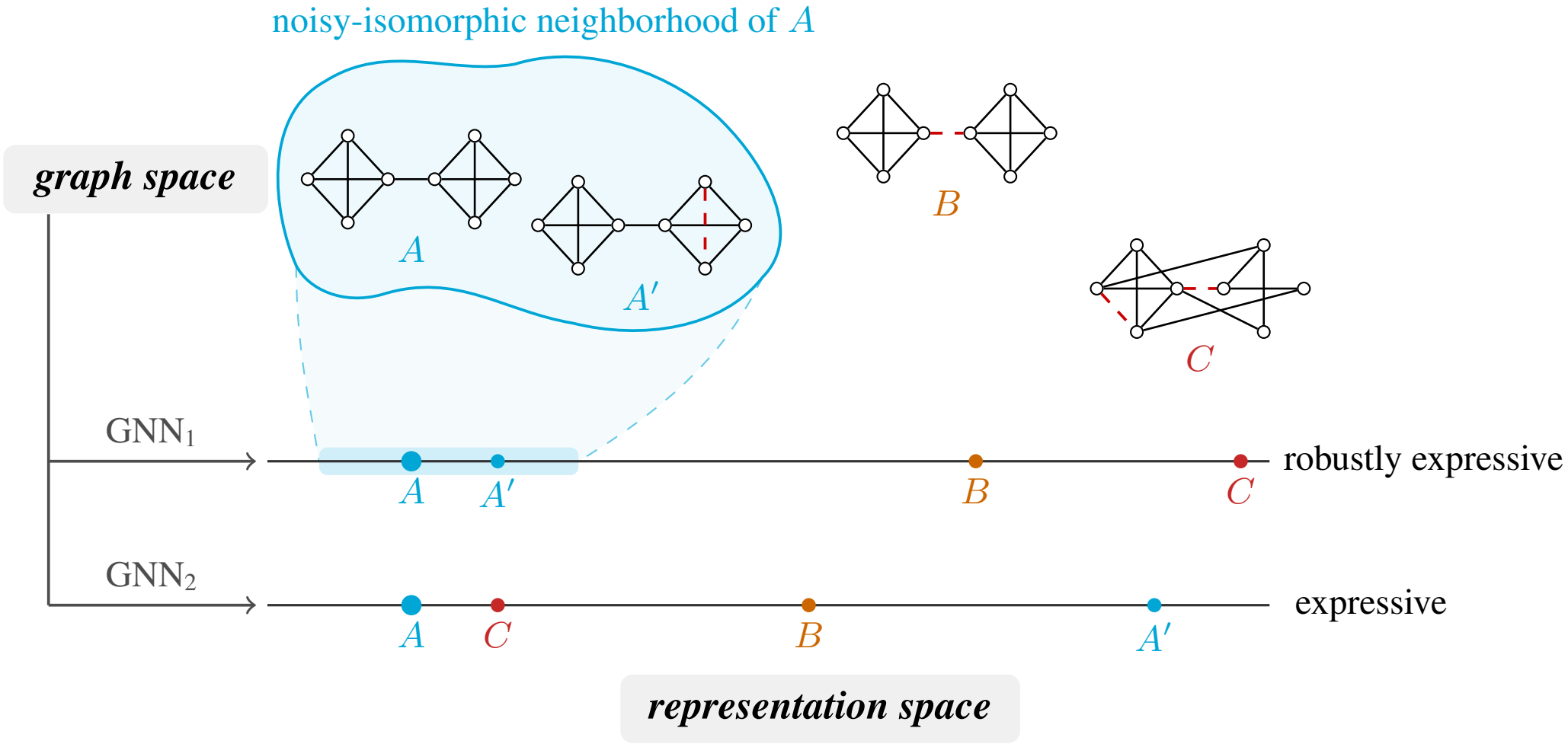

The classical notion of expressivity based on graph isomorphism tests is inherently binary and noiseless, as it certifies in the graph representations whether separation exists, but does not account for how much separation is achieved, and how robust that separation is under structural perturbations.
This limitation becomes critical in practice, 
where real-world graphs are often subject to perturbations due to measurement noise or incomplete observations.
In such regimes, a classically expressive GNN may map distinct graphs to representations with vanishing margin, or amplify small structural changes into large embedding differences (see GNN\textsubscript{2} in Figure~\ref{fig:motivating_example}). Neither failure mode is captured by classical isomorphism-based expressivity theory.

These observations point to a fundamental gap: classical expressivity theory does not account for robustness against structural noise. Recent work has moved beyond binary graph discrimination by developing quantitative measures of graph similarity, such as Wasserstein WL kernel \citep{togninalli2019wasserstein}, WL-based distance \citep{chen2022weisfeiler} and Tree-Mover distance \citep{chuang2022tree}, and by establishing connections between graph  similarity and the discriminative power of GNNs within a continuous graphon framework \citep{boker2023fine}. Another line of research examines the relationship between expressivity and particular sources of noise, such as parameter bit-flip attacks \citep{kummer2025relationship} and noise introduced to ensure differential privacy \citep{indri2026privacy}.

In this work, we take a different perspective. Rather than quantifying graph similarity through a predefined metric or focusing on a particular noise mechanism, we ask: \textit{when the identity of a graph or its nodes is preserved under noise, can GNNs still reliably distinguish the graph from its structurally perturbed versions?}
To address this question, we draw inspiration from research on graph alignment and graph matching \cite{cullina2017exact,mossel2020seeded, barak2019nearly, wu2023testing, ganassali2020tree}, which studies recovering node correspondence between noisy observations of the same underlying graph.
Building on this connection, we introduce a notion of {\em noisy isomorphism} and develop a framework for robust expressivity that extends the classical isomorphism-based theory to noisy graphs and their learned representations. The main contributions of the paper are summarized as follows.

\vspace{-3mm}
\begin{itemize}[leftmargin=10pt, itemsep=-0pt]
    \item \textbf{Robust expressivity framework.} (Section~\ref{sec:framework}) 
    We introduce an alignment-based notion of noisy
    isomorphism that characterizes a neighborhood of structural perturbations under which the node alignment remains recoverable.  We extend this idea from graph space to GNN representation space, formulating robust expressivity for both node-level and graph-level representations by requiring them to preserve the structural distinctions captured by noisy isomorphism.

\vspace{-0mm}
    \item \textbf{Robust expressivity conditions.} (Section~\ref{sec:condition})
    For node-level representations, we derive a sufficient condition for noisy node alignment recovery based on the inter-orbit representation margin and perturbation sensitivity. For graph-level representations, we establish a local separation guarantee governed by the same inter-orbit margin and encoder stability. Together, these results show how the interplay between discriminability and stability governs the preservation of GNN discriminative power under noise.

    \item \textbf{Empirical validation.} (Section~\ref{sec:exp_val})
     We investigate robust expressivity through node-alignment and noisy graph-pair classification experiments.  Our results show that deeper GNNs can remain discriminative on clean graphs while becoming fragile under perturbations due to margin collapse.  This suggests that oversmoothing primarily harms \emph{robust expressivity}, rather than necessarily destroying exact expressivity, thereby reconciling WL-based expressivity theory~\cite{xu2018powerful} with oversmoothing theory~\cite{oono2019graph}. 
    Code is available on GitHub\footnote{\url{https://github.com/NingZhang-Git/Robust_Expressivity}}.
\end{itemize}

% \section{Preliminaries}

\section{Background and problem definition}

\subsection{Notations}

In this paper, we denote a graph $G = (\mathcal{V}, \mathcal{E})$, where 
$\mathcal{V}$ is the node set and $\mathcal{E}$ is the edge set. 
Given an ordering of the nodes $\mathcal{V} = \{1,2,\ldots,n\}$, the graph can be represented by its adjacency matrix $A \in \{0,1\}^{n \times n}$, where $A_{ij}$ denotes the  edge between nodes $i$ and $j$.

% \vspace{-1mm}
\paragraph{Permutation on graphs.} Let $[n] = \{1,2,\ldots,n\}$, and let $\mathcal{S}_n$ denote the permutation group on $[n]$. Each permutation $\pi\in\mathcal{S}_n$ is represented by a permutation matrix $P\in\{0,1\}^{n\times n}$, where $P_{\pi(i),i}=1$ for all $i\in[n]$, and all other entries are zero. We denote the set of all such matrices by $\mathcal{P}_n$. Throughout this paper, we slightly abuse notation by conflating the permutation $\pi \in \mathcal{S}_n$ with its matrix $P\in \mathcal{P}_n$.
Given a graph $G$ with node set labeled by $[n]$, resulting in adjacency matrix $A$, the action of a permutation $\pi$ on $G$ is given by $A \mapsto P A P^\top$, which corresponds to the node relabeling $i \mapsto \pi(i)$.

\begin{definition}[Automorphism]
   Given a graph with node set $[n]$ and adjacency matrix $A$. Its \textit{automorphism group} is
\begin{equation}
    \mathrm{Aut}(A) = \bigl\{ P \in \mathcal{P}_n : A = P A P^T \bigr\}.
\end{equation}
\end{definition}
Each $P \in \mathrm{Aut}(G)$ represents a relabeling of nodes that leaves the graph structure unchanged. We assume that $\operatorname{Aut}(A)\neq\mathcal P_n$, i.e., the graph is neither empty nor complete.
\begin{definition}[Equivalent nodes]
Two nodes $i, j$ in graph $A$ are \textit{equivalent} (or \textit{indistinguishable}) if there exists $\pi \in \mathrm{Aut}(A)$ such that $\pi(i) = j$. We denote this by $i \simeq j$.
% This defines an equivalence relation on $[n]$, which partitions the nodes into equivalence classes named \textit{orbits} $\{\mathcal{O}_k\}_{k=1}^K$, where $\bigcup_{k=1}^K \mathcal{O}_k = [n]$ and $\mathcal{O}_k \cap \mathcal{O}_\ell = \emptyset$ for $k \ne \ell$.
\end{definition}
\begin{definition}[Orbits]
The equivalence classes induced by node equivalence on the node set $[n]$ are called \textit{orbits}, denoted $\{\mathcal{O}_k\}_{k=1}^K$. For any orbit $\mathcal{O}_k$ and any nodes $i, j \in \mathcal{O}_k$, we have $i \simeq j$. These orbits form a partition of $[n]$, satisfying $\bigcup_{k=1}^K \mathcal{O}_k = [n]$ and $\mathcal{O}_k \cap \mathcal{O}_\ell = \emptyset$ for $k \ne \ell$.
\end{definition}

For node-level tasks, where node labelling matter, we consider \emph{labeled graphs} and identify each graph with its adjacency matrix. Let $A$ and $A'$ be two adjacency matrices defined with respect to a common labeling of the node set $[n]$. 
The \emph{edit distance} between $A$ and $A'$ is defined as 
\begin{align}
\label{eq:edit_dist}
    d(A, A') = \|A - A'\|_1.
\end{align}
Two labeled graphs are considered equivalent if and only if $A = A'$. 

For graph-level tasks, where the node labelling are irrelevant,  we consider \emph{unlabeled graphs}. We use $G_A$ to denote the {unlabeled graph} associated with $A$. The distance between two unlabeled graphs $G_A$ and $G_{A'}$ is defined as
\begin{align}
\label{eq:graph_dist}
    d(G_A, G_{A'}) = \min_{P\in \mathcal{P}_n}\|A-PA'P^T\|_1.
\end{align}
Two unlabeled graphs are equivalent, denoted by $G_A=G_{A'}$, if they have identical structures regardless of their node labeling.
\begin{definition}[Isomorphic graphs]
    Two labeled graphs $A$ and $A'$ are \emph{isomorphic} if there exists a permutation $P \in \mathcal{P}_n$ such that $A =PA'P^T$, or equivalently, if $d(G_A, G_{A'}) = 0$. We denote this by $A\simeq A'$ or $G_A = G_{A'}$.
\end{definition}

\subsection{GNN representation power and graph isomorphism test}

\paragraph{Graph neural networks.}
In this paper, we consider a broad class of GNNs that operate by iteratively aggregate information from neighboring nodes, including widely used architectures such as message passing neural networks and graph convolutional networks. Given a input graph $A$, we denote the resulting node representations by $f(A)$ and graph representations are subsequently obtained by applying  a pooling or read out function $g\circ f(A)$.

Existing studies of GNN expressivity mainly focus on the expressive power of model classes, examining whether certain GNN architectures can distinguish non-isomorphic graphs \cite{xu2018powerful} or achieve universal approximation under suitable choices of model parameters \cite{chen2019equivalence}. 
In this paper, we study expressivity at the level of individual representation function, focusing on the structural distinctions captured by a GNN model with fixed parameters rather than those attainable by the model class as a whole. This perspective is closer to the formulations in \cite{srinivasan2019equivalence,kummer2025relationship}. Building on this perspective, we investigate the extent to which the structural distinctions captured by a given representation function are preserved under perturbations. 
Given that node-level and graph-level representations of GNNs exhibit different symmetry restrictions, we discuss them separately.

\paragraph{Node-level expressivity.} 
We consider a graph $A$ and its node embedding $f(A) \in \mathbb{R}^{n\times d}$. This node-level representation must satisfy 
\textit{permutation equivariance}, i.e.,  $f(PAP^T) = P f(A)$ for all $P \in \mathcal{P}_n$,
which means that permuting the node labeling consistently permutes the node embeddings. For node-level representation, a GNN model $f$ is maximally expressive if it produce different node embeddings for any pair of non-equivalent nodes \cite{srinivasan2019equivalence}.
\begin{definition} [Maximally expressive node representation]
\label{def:node-expressive}
    A model $f$ is maximally expressive at node level, if and only if, for every graph $A$ and all $i, j \in \mathcal{V}$:
    \begin{equation}
    \label{eq:max-node}
        [f(A)]_i = [f(A)]_j \iff  i \simeq j.
    \end{equation}
\end{definition}
In Definition~\ref{def:node-expressive}, the \textit{if} direction ($\Leftarrow$) follows directly from the permutation equivariance: for any $P \in \aut(A)$, we have $f(A) = f(PAP^T) = Pf(A)$, therefore, nodes within the same orbit are indistinguishable in their representation space. The \textit{only if} direction  ($\Rightarrow$) captures the discriminative power, requiring any non-equivalent nodes to have distinct embeddings.

\paragraph{Graph-level expressivity.} We consider graph-level representations obtained by applying a \textit{permutation invariant} pooling function $g$ to the node embedding $f(A)$, such that
    $g\circ f(A) = g \circ f(PAP^T)$ for all $ P \in \mathcal{P}_n$.
Common pooling functions include sum pooling, max pooling and learnable multiset functions such as deep sets \cite{zaheer2017deep}.
For graph-level representation, a model is \textit{maximally expressive} if it produces distinct representations for any pair of non-isomorphic graphs.
\begin{definition}[Maximally expressive graph representation]
\label{def:graph-expressive}
    A permutation-invariant model $g\circ f$ is maximally expressive at the graph level if and only if, for any two graphs $A$ and $A'$,
\begin{equation}
\label{eq:graph-exp}
   g\circ f(A) = g \circ f(A') \iff A \simeq A',
\end{equation}
\end{definition}

In Definition~\ref{def:graph-expressive}, the \textit{if} direction 
($\Leftarrow$) is guaranteed by construction in permutation invariant GNNs. The \textit{only if} direction ($\Rightarrow$) captures true discriminative power and is a harder condition to satisfy. 

Although maximally expressive representations can be defined theoretically, constructing a computationally efficient GNN that achieves maximal expressivity over arbitrary graphs remains an open problem. In particular, such a model, if efficiently computable, would enable solving the graph isomorphism problem, one for which no polynomial-time algorithm is currently known.  %directly through representation comparison. 
This highlights the tension between model expressivity and computational tractability in graph representation learning.  
Nevertheless, these maximally expressivity representations provides a natural starting point for our robustness analysis, as it imposes the strongest structural discrimination. By establishing robustness conditions in this idealized setting, we can subsequently relax it to practical models by considering only the distinctions they are capable to represent, as discussed in Section~\ref{sec:condition}.

\section{From noisy isomorphism to robust expressivity}
\label{sec:framework}

Classical expressivity, based on exact isomorphism test, characterizes equivalence of nodes and graphs in a noiseless setting. Real-world graphs are often subject to noise, however, and this motivates a noise-aware generalization of the exact graph isomorphism test, as well as the corresponding notion of robust expressivity.

\subsection{From graph alignment to noisy isomorphism}
Under small structural perturbations, a noisy copy of graph $A$ may no longer be isomorphic to itself. Nevertheless, the two graphs can retain sufficient structural correlation for their underlying node correspondence to remain recoverable \cite{pedarsani2011privacy,barak2019nearly,mossel2020seeded,cullina2017exact}.
Recovering such node correspondence between two graphs is known as graph alignment or graph matching.
In particular, \cite{cullina2017exact} establishes conditions for exact node alignment recovery for correlated Erd\H{o}s--R\'enyi graphs.
The authors prove that minimizing edit distance between $A$ and $PA'P^T$ uniquely recovers the true node correspondence despite small structural noise, while the same method produces non-unique solutions when noise increases and the correlation between the graphs are too weak.
Motivated by the results, we introduce the following criterion to define a noisy-isomorphic neighborhood of a graph. 
\begin{definition}[Noisy isomorphism]
\label{def:noisy-isomorphism}
For a source graph $A$, we say that graph $A'$ is a \emph{alignment-preserving} perturbation of $A$ if 
\begin{equation}
\label{eq:noisy-iso}
    \|A-A'\|_1
    <
    \min_{P\notin\operatorname{Aut}(A)}
    \|PAP^T-A'\|_1.
\end{equation}
We denote by $\mathcal N(A)$ the set of all $A'$ satisfying \eqref{eq:noisy-iso}.

For unlabeled graph $G_A$, we extend this notion by considering all possible node relabelings. Specifically, we define the {noisy-isomorphic neighborhood} of $G_A$ as 
\begin{equation}
\label{eq:noisy-neighborhood-graph}
    \mathcal N(G_A)
    =
    \left\{
    G_{A'}:
    \exists P\in\mathcal P_n
    \text{ such that }
    PA'P^T\in\mathcal N(A)
    \right\}.
\end{equation}
In other words, $G_{A'}\in\mathcal N(G_A)$ if some labeling of nodes in 
$G_{A'}$ satisfies the noisy-isomorphism condition \eqref{eq:noisy-iso} 
relative to $A$.
\end{definition}

Unlike exact graph isomorphism, noisy isomorphism defines a directional and source-dependent neighborhood within which node correspondence remains recoverable.  Intuitively, $\mathcal{N}(A)$ is the strict Voronoi region of $A$ among its distinct node relabelings, and $\mathcal N(G_A)$ is its projection onto the space of unlabeled graphs, capturing alignment recoverability without fixed node labels.
For node-level tasks, where node labelling determines the ground-truth alignment, $\mathcal{N}(A)$ characterizes perturbations that preserve this node correspondence. For graph-level tasks, where node labeling is irrelevant,
${\mathcal{N}}(G_A)$ additionally accounts for arbitrary relabeling of nodes in the graphs, and satisfies ${\mathcal{N}}(G_{QAQ^T})={\mathcal{N}}(G_A)$ for any $Q\in\mathcal{P}_n$. 
Throughout the paper, we use $G_{A'}\in\mathcal N(G_A)$ to denote an unlabeled noisy-isomorphic neighbor of $A$, where $A'$ denotes the labeled graph with optimal edit distance.
Note that noisy isomorphism does not explicitly constrain the magnitude of structural perturbations. In practice, one may additionally impose an upper bound on the optimal edit distance to ensure structural proximity, as discussed in Section~\ref{sec:robust-graph}.

\paragraph{Properties of noisy-isomorphic neighbors.}
Prior work \cite{cullina2017exact} studies this alignment recovery criteria from a statistical perspective via correlated graph pair model. We further provide numerical simulations in Appendix~\ref{appx:simulation} to show that the noisy-isomorphism criteria \eqref{eq:noisy-iso} and \eqref{eq:noisy-neighborhood-graph} are more likely to be satisfied by slightly perturbed copies of a source graph than by independently sampled graphs. 
Here we further characterize properties of alignment-preserving perturbations.

Let $\mathcal{F}= \mathcal{E}(A)\triangle \mathcal{E}(A')$ denote the set of perturbed node pairs, where $\triangle$ denotes symmetric difference.
For a permutation $P\in \mathcal{P}_n$, let $\mathcal{D}_P= \mathcal{E}(A)\triangle \mathcal{E}(PAP^T)$
be the set of node pairs that distinguish $A$ from $PAP^T$ following node relabeling.

\begin{restatable}{proposition}{propEdg}
\label{prop:noisy-edge}
A labeled graph $A'$ belongs to $\mathcal N(A)$
if and only if
\begin{equation}
    \label{eq:noisy-edge-condition}
    |\mathcal{D}_P\cap \mathcal{F}|
    <
    1/2 |\mathcal{D}_P|,
    \qquad
    \forall P\notin\operatorname{Aut}(A).
\end{equation}
\end{restatable}

\begin{restatable}{proposition}{propRad}
\label{prop:small-perturbation}
Let $\delta_A
    = \min_{P\notin\operatorname{Aut}(A)}
    \|A-PAP^T\|_1$
denote the minimum distance between $A$ and its
distinct node relabeled adjacency matrix. Then, for any labeled
graph $A'$,
\begin{equation}
\label{eq:sufficient}
    d(A,A') < 1/2\;\delta_A
    \quad\Longrightarrow\quad
    A'\in\mathcal N(A).
\end{equation}
\end{restatable}

\begin{restatable}{proposition}{propAut}
\label{prop:noisy-aut}
For any $A'\in\mathcal{N}(A)$, $\operatorname{Aut}(A')
    \subseteq
    \operatorname{Aut}(A)$.
Consequently, every automorphism orbit of $A'$ is
contained in an automorphism orbit of $A$.
\end{restatable}

Proofs for all three propositions are presented in Appendix~\ref{appx:proof}. Here, Proposition~\ref{prop:noisy-edge} shows that node alignment recoverability depends not only on the magnitude of edge perturbations but also on their locations. More specifically, the ground-truth alignment remains recoverable if fewer than half of the node pairs distinguishing it from any incorrect alignment are corrupted.
Therefore, perturbations with the same edit distance may have different effects on alignment recoverability, and we provide more illustrative examples in Appendix~\ref{appx:example}.
Proposition~\ref{prop:small-perturbation} further states that any perturbation sufficiently small (less than half the minimum distance between distinct relabelings of $A$) is guaranteed to preserve alignment recoverability. 
Finally, Proposition~\ref{prop:noisy-aut} provides a connection between alignment recoverability and the preservation of node-level distinctions, showing that alignment-preserving perturbations $A'\in \NIA$ cannot merge existing orbits (see graph $B$ in Figure~\ref{fig:motivating_example} for an counterexample).

\subsection{Robust expressivity under noisy alignment criteria}
    \paragraph{Node-level (permutation-equivariant) representation.}
    Let $f(A) \in \mathbb{R}^{n \times d}$ denote the node embeddings of graph $A$, and let $\{\mathcal{O}_k\}_{k=1}^K$ be its automorphism orbits. We define $\mathcal{H}_A =\{P\in\mathcal{P}_n : P(\mathcal{O}_k)=\mathcal{O}_k,\ \forall k\}$ as the set of orbit-preserving permutations, where $\operatorname{Aut}(A)\subseteq\mathcal H_A$.
    
In the noisy case, when $A'\in\mathcal N(A)$, the ground-truth node alignment remains recoverable from the graph structure. We require this recoverability to be preserved in the learned node representations, up to automorphism orbits. Specifically, robust node-level expressivity requires
\begin{align}
    \label{eq:noise-node}
    \|f(A)-f(A')\|_1
    <
    \min_{P\notin\mathcal{H}_A}
    \|Pf(A)-f(A')\|_1.
\end{align}
In other words, the ground-truth alignment must achieve a strictly lower representation-alignment cost than any permutation that maps nodes across distinct automorphism orbits of $A$.
    \paragraph{Graph-level (permutation-invariant) representation.}
   Let $g \circ f(A) \in \mathbb{R}^d$ denote the  embedding of graph $A$. When $G_{A'}\in\mathcal N(G_A)$, the graph $G_{A'}$ is a noisy-isomorphic neighbor of $G_A$. We require this structural relationship to be preserved in the learned graph representations. Specifically, robust graph-level expressivity requires
    \begin{align}
        \label{eq:noise-graph}
        \|g\circ f(A) - g\circ f(A')\|_1 
        < 
        \min_{G_B \not\in \mathcal{N}(G_A)} 
        \|g\circ f(A) - g\circ f(B)\|_1 \quad \forall G_{A'}\in \mathcal{N}(G_A)
    \end{align}

The intuition behind the conditions above is that robust expressivity aims to preserve structural recoverability under noise in the learned representation space.
At the node level, this means that two graphs with recoverable node correspondence \eqref{eq:noisy-iso} remains distinguishable in their representation space up to automorphism orbits \eqref{eq:noise-node}. 
At the graph level, it requires noisy-isomorphic neighbors \eqref{eq:noisy-neighborhood-graph} to remain closer to the source than graphs outside its neighborhood \eqref{eq:noise-graph}.
Together, these conditions extend classical expressivity from distinguishing exact graph structures to preserving structural distinctions under perturbations.

\section{Margin certificates for robust expressivity}
\label{sec:condition}

\subsection{Characterize robust expressivity of node-level representations}
Recall that two nodes $i \simeq j$ are {equivalent} if there exists $P \in \mathrm{Aut}(G)$ mapping $i$ to $j$.  A maximally expressive GNN maps only equivalent nodes to identical embeddings. 
We now characterize when this discriminative power is preserved under alignment-preserving perturbations.

\begin{restatable}{theorem}{robustNode}
\label{prop:robust-node}
Let $A$ be the adjacency matrix of a source
graph and $A'\in\mathcal N(A)$ a perturbed graph.
Let $\gamma_{f,A}= \min_{i\not\simeq j} \|[f(A)]_i-[f(A)]_j\|_1$ denote the minimum inter-orbit separation.  If
\begin{equation}
\label{eq:robust-node}
\|f(A)-f(A')\|_1<\gamma_{f,A},
\end{equation}
then $f$ satisfies the node-level robust
expressivity condition~\eqref{eq:noise-node}
for the pair $(A,A')$.
\end{restatable}

See Appendix~\ref{appx:proof-robustNode} for a proof. Here, the inter-orbit margin \(\gamma_{f,A}\) quantifies the minimum separation between structurally inequivalent nodes in the source graph. Theorem~\ref{prop:robust-node} shows that, when the change in learned representation is smaller than this margin, the ground-truth node correspondence remains optimal against all orbit-crossing permutations \eqref{eq:noise-node}. This condition \eqref{eq:robust-node} highlights the interplay between discriminability and stability in governing robust expressivity: it is not merely the existence of separation between structurally inequivalent nodes, but the magnitude of this separation relative to representation perturbations that determines whether alignment recoverability can be certified.

\paragraph{Practical relaxations.}
Theorem~\ref{prop:robust-node} provides a sufficient condition for preserving distinctions between automorphism orbits under noise.
In practice,  one may only need to preserve the distinctions captured by a given model or required by a downstream task, and we present the following relaxations.

\noindent{\textit{Model-aware robust expressivity}.}  Practical GNNs have limited discriminative power and may fail to distinguish nodes from different orbits (e.g., MPNNs bounded by $1$-WL expressivity). A natural relaxation is therefore to replace the orbit-level margin with the minimum embedding separation:
\begin{equation}
    \label{eq:robust-node-model}
    \|f(A) - f(A')\|_1 
    \;<\; 
    \min_{\substack{ [f(A)]_i \neq [f(A)]_j}} 
    \bigl\|[f(A)]_i - [f(A)]_j\bigr\|_1 \triangleq \gamma_{f(A)}.
\end{equation}
This relaxation preserves the node distinctions captured by $f$, without requiring knowledge of the automorphism orbits of $A$.

\noindent{\textit{Task-aware robust expressivity}.}
In tasks such as node classification, distinguishing nodes with different class labels may be sufficient for the downstream task. We therefore consider the minimum separation between representations of nodes with different class labels:
\begin{equation}
    \label{eq:robust-node-task}
    \|f(A) - f(A')\|_1 
    \;<\; 
    \min_{y_i \neq y_j} \bigl\|[f(A)]_i - [f(A)]_j\bigr\|_1 \triangleq \gamma_{f(A), T}.
\end{equation}

Together, these formulations provide a hierarchy of robust expressivity conditions on node representation, from preserving all structural distinctions \eqref{eq:robust-node} to those captured by the model \eqref{eq:robust-node-model} and those relevant to the downstream task\eqref{eq:robust-node-task}. As the requirements for structural recoverbility are relaxed, the corresponding robustness conditions become less restrictive.

\subsection{Characterize robust expressivity of graph-level representations}
\label{sec:robust-graph}
We now extend our analysis to graph-level representations.
Unlike node-level tasks, graph-level tasks require
distinguishing different graphs while remaining invariant
to node relabeling. Recall that robust graph-level
expressivity \eqref{eq:noise-graph} requires noisy-isomorphic graphs to remain closer in representation space than graphs outside the noisy-isomorphic neighborhood.
Here, we investigate how the structural properties of noisy isomorphism, together with discriminability and stability of node-level representation, induce such separation at the graph level.

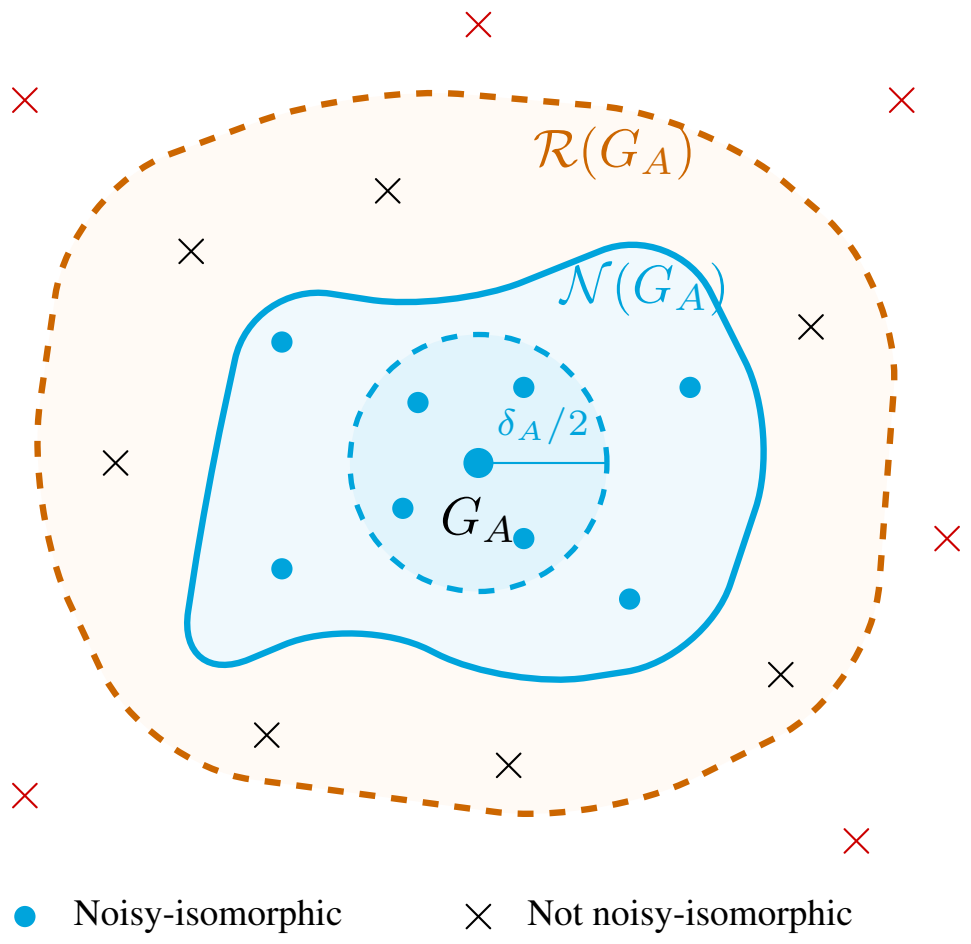
\begin{wrapfigure}{r}{0.5\textwidth}
    \centering
    \begin{tikzpicture}[scale=1]

    % Outer region: orbit-compatible graphs
    \draw[dashed, rounded corners=20pt,
          orange!80!black, line width=1.2pt,
          fill=orange!4]
        (-2.7,1.8) -- (-0.8,2.5) -- (1.5,2.3)
        -- (2.8,1.2) -- (2.6,-1.5)
        -- (0.8,-2.4) -- (-2.2,-2.0)
        -- (-3,-0.3) -- cycle;

    % Noisy-isomorphism neighborhood
    \draw[rounded corners=15pt,
          cyan!90!black, line width=1.2pt,
          fill=cyan!5]
        (-1.5,1.2) -- (-0.2,1.0) -- (1.3,1.6)
        -- (2,0.2) -- (1.5,-1.3)
        -- (0.2,-1.5) -- (-0.8,-1.0)
        -- (-2,-1.5) -- (-1.8,-0.2) -- cycle;

    % Sufficient edit-distance ball
    \draw[dashed,cyan!90!black, line width=1pt,
          fill=cyan!10]
        (0,0) circle (0.85);

    % Source graph
    \node[circle, fill=cyan!90!black,
          inner sep=2pt, label=below:$G_A$]
          (A) at (0,0) {};

    % Structural alignment radius
    \draw[cyan!90!black] (0,0) -- (0.85,0)
        node[midway, above, font=\scriptsize]
        {$\delta_A/2$};

    % Noisy-isomorphic graphs
    \foreach \x/\y in {
        -0.4/0.4, -0.5/-0.3, 0.3/0.5,
        0.3/-0.5, -1.3/-0.7, 1.4/0.5,
        1.0/-0.9, -1.3/0.8
    } {
        \fill[cyan!90!black] (\x,\y) circle (2pt);
    }

    % Orbit-compatible but not noisy-isomorphic
    \foreach \x/\y in {
        -1.9/1.4, -0.6/1.8, 2.2/0.9,
        2/-1.4, -1.4/-1.8, 0.2/-2, -2.4/0
    } {
        \node at (\x,\y) {$\times$};
    }

    % Orbit-incompatible graphs
    \foreach \x/\y in {
        -3/2.4, 0/2.9, 2.8/2.4,
        3.1/-0.5, -3/-2.2, 2.5/-2.5
    } {
        \node[red!80!black] at (\x,\y) {$\times$};
    }

    % Region labels
    \node[orange!80!black] at (0.9,2.05)
        {$\mathcal R(G_A)$};

    \node[cyan!90!black] at (1.1,1.15)
        {$\mathcal N(G_A)$};

    % Legend
    \fill[cyan!90!black] (-3,-3.0) circle (2pt);
    \node[right, font=\scriptsize] at (-2.8,-3.0)
        {Noisy-isomorphic};
    \node at (0,-3) {$\times$};
    \node[right, font=\scriptsize] at (0.2,-3)
        {Not noisy-isomorphic};

    % \node[red!80!black] at (-3,-3.8) {$\times$};
    % \node[right, font=\scriptsize] at (-2.8,-3.8)
    %     {Orbit-incompatible};

    \end{tikzpicture}
    \caption{Sufficient and necessary conditions for
    noisy isomorphism neighborhood of $G_A$.
    The edit-distance ball of radius $\delta_A/2$
    lies within the noisy-isomorphic neighborhood
    $\mathcal N(G_A)$, which is contained in the
    orbit-compatible set $\mathcal R(G_A)$.}
    \vspace{-12pt}
    \label{fig:radius}
\end{wrapfigure}

\paragraph{Graph space characterization of noisy-isomorphic
neighbors.}
For a source graph $G_A$, we first establish a separation property of its noisy-isomorphic neighborhood $\mathcal{N}(A)$.
Recall that we have defined the structural alignment margin as $\delta_A = \min_{P\notin\operatorname{Aut}(A)}\|A-PAP^T\|_1$. According to Proposition~\ref{prop:small-perturbation}, if
\begin{equation}
\label{eq:structural-lower-bound}
d(G_A,G_{A'})< 1/2{\delta_A},
\end{equation}
we have that $G_A' \in \mathcal{N}(G_A)$, in other words, the open edit-distance ball of radius $\delta_A/2$ lies within the noisy-isomorphic neighborhood.
This radius $\delta_A$ depends on the structural symmetries of the source graph and provides a conservative sufficient condition for alignment recoverability.

On the other hand, Proposition~\ref{prop:noisy-aut} further provides a necessary condition for noisy isomorphism: there must exist a node relabeling under which the orbit partition of $A'$ refines that of $A$.
Let $\mathcal O_A$ denote the orbit partition of $A$,
and write $\mathcal O_B\preceq\mathcal O_A$ if every
orbit of $B$ is contained in an orbit of $A$.
We define the set of orbit-compatible graphs as $\mathcal R(G_A)=
    \left\{
        G_B:
        \exists P\in\mathcal P_n,\ 
       \mathcal O_{PBP^\top}\preceq\mathcal O_A
    \right\}$.
Combining the sufficient and necessary conditions,
we have 
\begin{align*}
    \left\{
        G_{A'}:
        d(G_A,G_{A'})<\frac{\delta_A}{2}
    \right\}
    \subseteq
    \mathcal N(G_A)
    \subseteq
    \mathcal R(G_A).
\end{align*}

\paragraph{Node representation
discriminability.}
We measure the discrepancy between node representation
multisets using the Wasserstein distance $d_W(X,Y)=
\min_{P\in\mathcal P_n}\|X-PY\|_1$.
% \begin{equation}
% .
% % \label{eq:graph-wasserstein}
% \end{equation}
Recall that we have defined the minimum inter-orbit representation
margin of the source graph as
$\gamma_{f,A}
    =
    \min_{i\not\simeq_A j}
    \|[f(A)]_i-[f(A)]_j\|_1$.
The following proposition establishes that node-level
discriminability induces graph-level separation
against orbit-incompatible graphs.

\begin{restatable}{proposition}{orbitf}
\label{prop:orbit_f}
Let $f$ be a permutation-equivariant GNN with $\gamma_{f,A}>0$.
For any graph $G_B\notin\mathcal R(G_A)$, we have $d_W(f(A),f(B))\geq\gamma_{f,A}$.
\end{restatable}

See Appendix~\ref{appx:prop_orbit_f} for a proof. The intuition behind the result above is that, for an orbit-incompatible graph
$G_B$, every node correspondence necessarily maps two
structurally inequivalent nodes of $A$ to two equivalent
nodes of $B$. Since equivalent nodes must have identical
representations under a permutation-equivariant encoder,
such a matching incurs a cost of at least
$\gamma_{f,A}$.

\paragraph{Robust graph-level expressivity.}
In practice, we are mainly interested in perturbations of bounded magnitude.
Given a perturbation budget $\delta>0$, we consider the
restricted noisy-isomorphic neighborhood $\mathcal N_\delta(G_A)=
    \left\{
        G_{A'}:
        d(G_A,G_{A'})<\min \{\delta, \delta_A/2\}
    \right\}$, and $\mathcal{N}_\delta(G_A) \subseteq \mathcal{N}(G_A)$.

For the GNN encoders, we make the following assumptions. For the node encoder $f$, we assume that there exists $L_A>0$ such that, for all $A'$ satisfying $d_G(G_A,G_{A'})<\min \{\delta, \delta_A/2\}$,
\begin{equation}
d_W(f(A),f(A'))
\leq L_A \min \{\delta, \delta_A/2\}.
\tag{A1}
\label{eq:A1}
\end{equation}
We further assume that the permutation-invariant
readout $g$ is bi-Lipschitz:
\begin{equation}
c\,d_W(X,Y)
\leq
\|g(X)-g(Y)\|_1
\leq
C\,d_W(X,Y).
\tag{A2}
\label{eq:A2}
\end{equation}

The first assumption \eqref{eq:A1} is a local robustness condition, which upper bounds how much node
representations change under local structural perturbations. Such stability bounds have been established for common GNN architectures \cite{kenlay2021interpretable,zhang2025stability}, and we provide more analysis in Appendix~\ref{appx:encoder}.
The second assumption \eqref{eq:A2} is a bi-Lipchitz condition on the function $g$, which has been proven in \cite{balan2025permutation} for sort-based functions (see Appendix~\ref{appx:readout} for details).

\begin{restatable}{theorem}{graphRobustExp}
\label{prop:graph-robust}
Let $f$ be permutation-equivariant and satisfy~\eqref{eq:A1} with $\gamma_{f,A}>0$, and let $g$ be a readout satisfying
\eqref{eq:A2}.
If
\begin{equation}
    CL_A\min \{\delta, \delta_A/2\}<c\gamma_{f,A},
    \label{eq:robust_graph_rad}
\end{equation}
then, for every $G_{A'}\in\mathcal N_\delta(G_A)$ and
 $G_B\notin\mathcal R(G_A)$,
    $\|g\circ f(A)-g\circ f(A')\|_1
    <
    \|g\circ f(A)-g\circ f(B)\|_1$.
\end{restatable}

See Appendix~\ref{appx:proof-robustGraph} for a proof. Theorem~\ref{prop:graph-robust} provides a relaxed certificate for robust graph-level expressivity by guaranteeing separation between bounded noisy-isomorphic perturbations $G_{A'}\in\mathcal{N}_\delta(G_A)$ and orbit-incompatible graphs  $G_B\notin\mathcal R(G_A)$. The condition in~\eqref{eq:robust_graph_rad} highlights the interplay between stability and discriminability in graph-level representations.
On the left-hand side, the local stability constant $L_A$ controls the representation deviation under small and alignment-preserving perturbations. On the right-hand side, the inter-orbit margin $\gamma_{f,A}$ induces separation from graphs whose orbit structures are incompatible with that of the source graph.
The readout $g$ further determines how well this separation is preserved in the graph-level representation space.
We note that the same inter-orbit margin $\gamma_{f,A}$ appears in both node-level alignment recoverability \eqref{eq:robust-node}  and graph-level discriminability against orbit-incompatible graphs, establishing a connection between robust expressivity at the two representation levels.

\section{Empirical validation}
\label{sec:exp_val}

Our theoretical analysis shows that a larger margin for representation separation $\gamma_{f,A}$ provides greater tolerance to structural perturbations for both node-level and graph-level representations. In this section, we empirically investigate how GNN architectures $f$ affect the robustness of their representation discriminability under noise.
All experiments are run on a single NVIDIA H100 GPU.

\paragraph{How does depth affect discriminative power?}
The discriminative power of GNNs depends on multiple factors, such as aggregation operators, network depth, and training objectives. Here, we focus in particular on {\em depth}, as it plays a important role in classical GNN expressivity theory. From the perspective of WL expressivity, message-passing layers expand the receptive field, potentially allowing GNNs to distinguish structures that shallower models cannot \cite{xu2018powerful}. However, oversmoothing analyses suggest that deep GNNs can gradually collapse node representations into a low-dimensional subspace, reducing representation diversity \cite{oono2019graph}. These two perspectives may seem contradictory: increasing depth can improve structural discriminability while simultaneously weakening separation in the learned embedding space.

Our framework reconciles these views by distinguishing between classical expressivity and robust expressivity. Classical WL expressivity is binary: it concerns whether non-equivalent nodes or graphs can be distinguished exactly. Robust expressivity is continuous: it depends on the magnitude of the separation margin relative to perturbation sensitivity as we have shown in \eqref{eq:robust-node} and \eqref{eq:robust_graph_rad}. We therefore hypothesize that deeper GNNs may preserve exact discriminability on clean inputs while losing robustness due to margin collapse caused by oversmoothing.

\subsection{Node-level experiment: Node alignment}
\label{sec:exp_depth}
To test our hypothesis, we investigate robustness of GNN expressivity under edge perturbations through a node alignment task. 
Given a clean graph and a perturbed copy of itself, the goal of alignment is to recover the ground-truth node correspondence. 
This task is highly sensitive to node-level expressivity: unlike node classification, which only requires separation of nodes with different class labels, node alignment requires individual node embeddings to remain sufficiently distinct.

\begin{figure}
    \centering
    \begin{subfigure}[b]{0.49\textwidth}
    \includegraphics[width=0.49\linewidth]{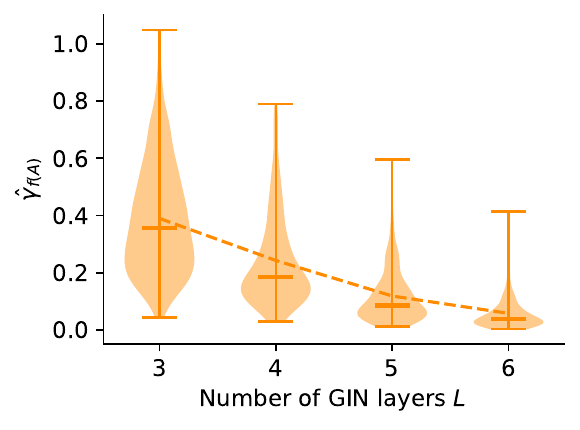}
    \includegraphics[width=0.49\linewidth]{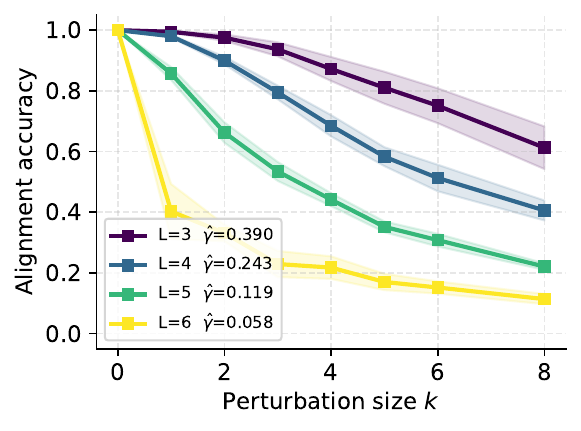}

    \includegraphics[width=0.49\linewidth]{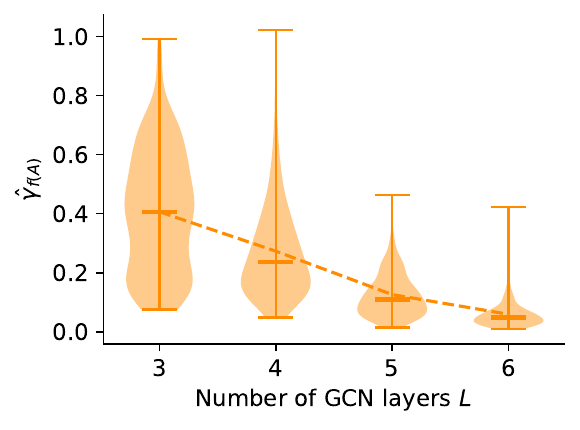}
    \includegraphics[width=0.49\linewidth]{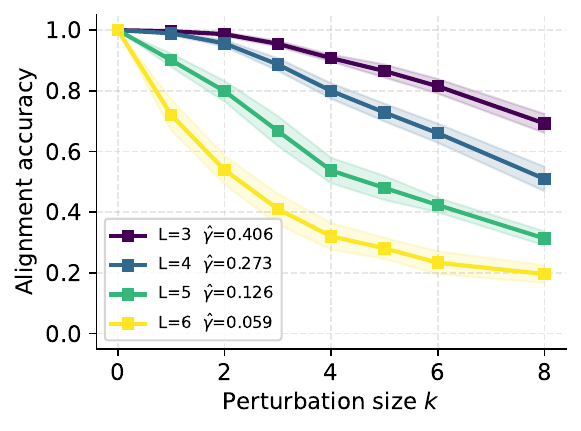}
    \caption{Barab\'asi--Albert graph}
    \label{fig:ENZYMES}
    \end{subfigure}
    \begin{subfigure}[b]{0.49\textwidth}
     \includegraphics[width=0.49\linewidth]{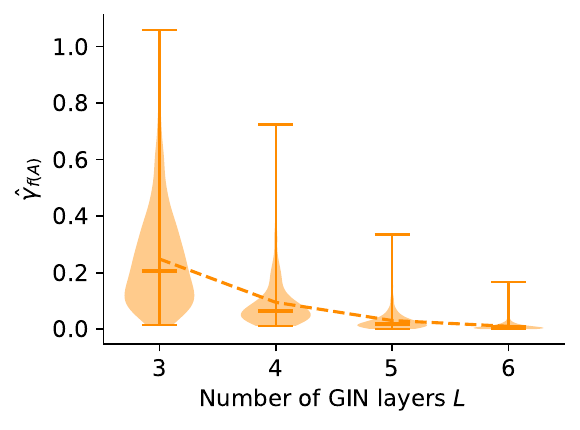}
    \includegraphics[width=0.49\linewidth]{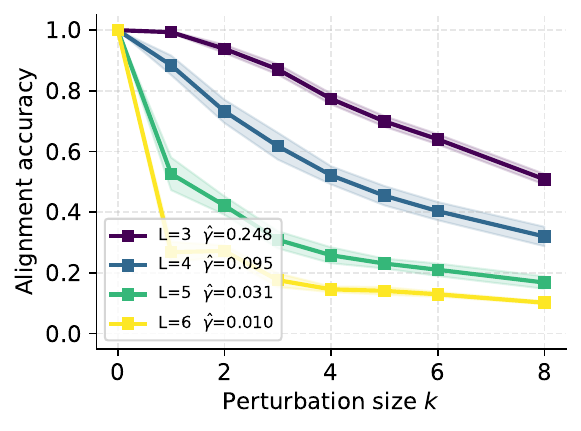}
    
    \includegraphics[width=0.49\linewidth]{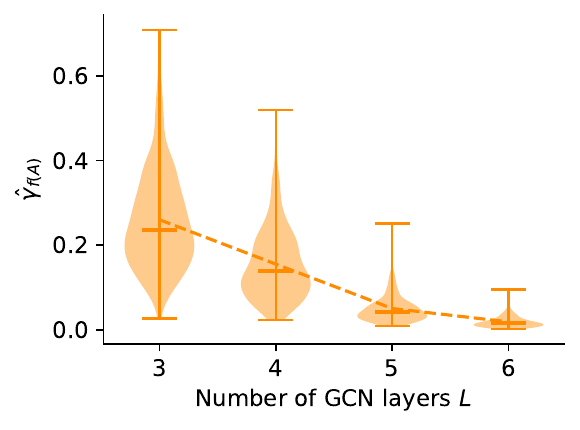}
    \includegraphics[width=0.49\linewidth]{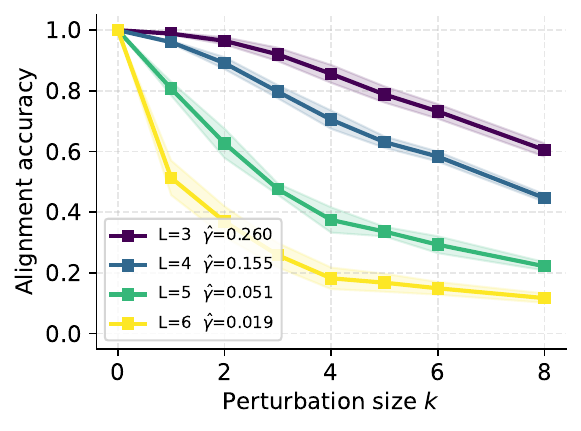}
    \caption{Erd\H{o}s--R\'enyi Graph}
    \label{fig:ER}
    \end{subfigure}
    \caption{Node alignment under edge perturbation with GIN (1st row) and GCN (2nd row). }
    \vspace{-12pt}
    \label{fig:node_align}
\end{figure}

We train GCN \cite{kipf2016semi} and GIN \cite{xu2018powerful} models of varying depth $L = \{3,4,5,6\}$ using the self-supervised Siamese training framework to learn node representations \cite{li2019graph} (see Appendix~\ref{appx:siamese} for more details). At test time, we generate perturbed copies of the input graphs by randomly flipping $k = \{0,1,\ldots, 8\}$ edges.
We then match node embeddings from the clean and perturbed graphs using the Hungarian algorithm, and report the node alignment accuracy. For each depth $L$, we also estimate the empirical inter-node margin $\hat{\gamma}_{f,A}
    =
    \min_{\substack{f_i \neq f_j}}
    \bigl\|
        [f(A)]_i - [f(A)]_j
    \bigr\|_1 $,
averaged over the test graphs as an empirical proxy for the orbit margin in Theorem~\ref{prop:robust-node}. We repeat each experiment five times and report the results on Erd\H{o}s--R\'enyi (ER) and Barab\'asi--Albert (BA) graphs in Figure~\ref{fig:node_align}.
Additional experimental details and results on stochastic block model, Watts--Strogatz, and ENZYMES graphs are provided in Appendix~\ref{appx:exp}.

Figure~\ref{fig:node_align} shows that the empirical margin decreases with $L$ as deeper GNNs make node representations increasingly similar. 
However, on unperturbed test-graph pairs ($k=0$), models of all depths achieve almost perfect alignment, indicating that clean discriminability remains largely intact despite shrinking representation margins.
As the perturbation $k$ increases, models with a larger $\hat\gamma_{f,A}$ retain higher alignment accuracy while deeper models degrade faster.  These comparisons suggest that oversmoothing induced by deeper GNNs primarily weakens robust expressivity, without necessarily compromising exact expressivity on clean graphs. 

\subsection{Graph-level experiment: Graph-pair classification}
\label{sec:exp_train}
We consider the following  graph-pair classification task using graphs sampled from the Erd\H{o}s--R'enyi (ER) model. Graph pairs are constructed as follows: (i) exactly isomorphic pairs (Isomo), obtained by randomly relabeling the nodes of a source graph; (ii) slightly perturbed pairs (Noisy), obtained by randomly flipping $k \in {1,2,3}$ edges of a source graph as a practical proxy for noisy isomorphism; and (iii) unrelated pairs (Irrel), consisting of two independently sampled graphs. We evaluate 200 test pairs per category (see Appendix~\ref{appx:more_exp_results}). 
This setting allows us to examine how network depth affects the distinction between exact isomorphism, small structural perturbations, and independently sampled graphs. 

\begin{figure}[tph]
    \centering
    \includegraphics[width=0.22\linewidth]{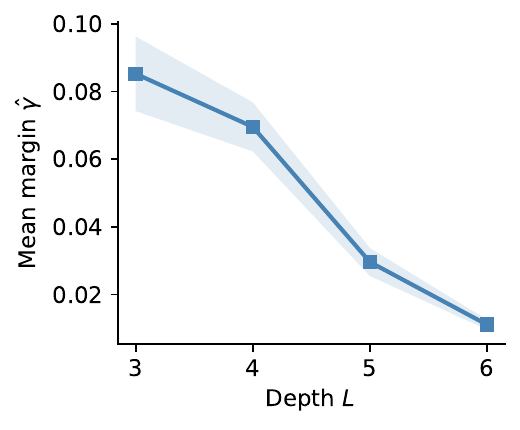}
    \includegraphics[width=0.77\linewidth]{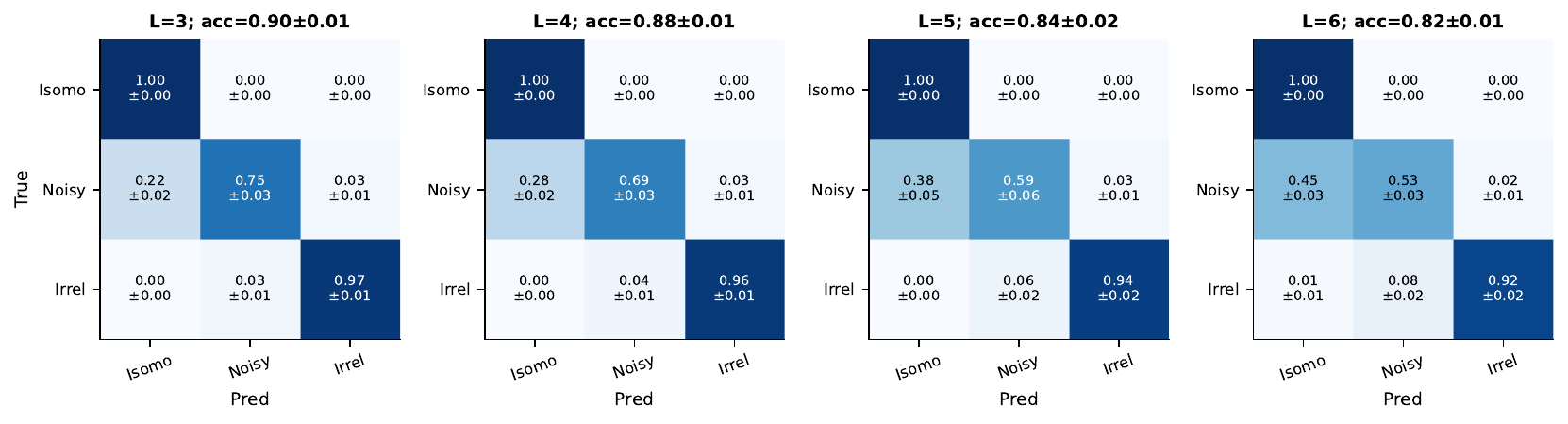}
    \caption{Node margin and confusion matrices for graph-pair classification.}
    \vspace{-12pt}
    \label{fig:confusion}
\end{figure}

We train GIN models with depth $L  = \{3,4,5,6\}$ and report in Figure~\ref{fig:confusion} the classification outcomes. The results show that classification becomes less reliable at larger depths, particularly
for perturbed graph pairs, where models increasingly misclassify Noisy pairs into the Isomo class, indicating that they lose discriminability under small structural perturbations. This observation is consistent with Theorem~\ref{prop:graph-robust}, which suggests that shrinking representation margins reduce the tolerance to structural perturbations. More results with different models and datasets are shown in Appendix~\ref{appx:exp_graph}. 

\section{Related work}

Although expressivity and robustness of GNNs have largely been investigated in isolation, recently, there has been a growing interest in joint study of the two. One line of research investigates how expressivity degrades under specific noise models motivated by real-world applications. 
\cite{kummer2025relationship} studies how bit-flip attacks, which degrade the model by manipulating the pre-trained model parameters, degrade GNN expressivity.
\cite{indri2026privacy} studies the trade-off between expressivity and differential privacy in graph representation learning. The authors show that homomorphism density embeddings can have sufficiently overlapping distributions for graphs differing by exactly one edge (satisfying differential privacy), while remaining distinguishable for non-isomorphic graphs. 

Another line of research consider assigning a metric space on graphs, allowing continuous notions of graph similarity and investigation on how GNNs may preserve the similarity. 
\cite{chen2022weisfeiler} introduces a WL-based distance to quantify the graph similarity beyond binary WL test, and and investigates the approximation capabilities of GNNs in the resulting metric space.
\cite{boker2023fine} further extends WL metrics to continuous graphons, investigating continuous, fine-grained expressivity through graphon-based distances and characterizing how the similarity of graphons relates to the outputs of MPNNs.

Our work is closely related to the second line of research but takes a different perspective. Instead of quantifying graph similarity, we focus on node alignment recoverability under structural noise, extending exact isomorphism to noisy isomorphism.
Our notion of robust expressivity extends the noisy-isomorphism criterion from graph space to representation space, linking the recoverability of structural alignments to the discriminative power of learned representations.
This formulation provides a source-dependent characterization of robustness, where the distinctions to be preserved are determined by the structural properties of each source graph.

\section{Discussion and future work}

In this paper, we propose a noise-aware notion of expressivity for GNNs based on noisy graph isomorphism. Our theory shows that robust expressivity is governed by representation margin: node- and graph-level discriminability can be certified under bounded perturbations. Experiments on node alignment and graph-pair classification support our theory, showing that deeper GNNs can preserve exact expressivity on clean graphs while losing robustness as margins collapse.  Overall, our study suggests that exact expressivity and robust expressivity are distinct but complementary notions, and that understanding the trade-off between discriminability and stability is key to designing practical GNNs that are generalizable \cite{sokolic2017robust}.

Our current scope is limited to graphs without node features. An important direction for future work is to extend the framework to attributed graphs, where node features or positional encoding \cite{huang2023stability} can partially break graph symmetries and interact with robust expressivity in nontrivial ways.  Moreover, our notion of noisy isomorphism, currently based on exact alignment recovery, could be further generalized to incorporate alternative testing criteria for identifying correlated graphs \cite{ganassali2020tree,mao2024testing}. 
Lastly, an important direction worth exploring is how the establish criteria for ensuring model expressivity under noise can inform new design principles for GNN models.

\section*{Acknowledgment}
NZ acknowledges support from the Engineering and Physical Sciences Research Council (EPSRC) and IBM.
The authors thank the anonymous reviewers for their constructive feedback.

\bibliographystyle{abbrv} 
\bibliography{references}

@inproceedings{morris2019weisfeiler,
  title={Weisfeiler and leman go neural: Higher-order graph neural networks},
  author={Morris, Christopher and Ritzert, Martin and Fey, Matthias and Hamilton, William L and Lenssen, Jan Eric and Rattan, Gaurav and Grohe, Martin},
  booktitle={Proceedings of the AAAI conference on artificial intelligence},
  volume={33},
  pages={4602--4609},
  year={2019}
}

@article{boker2023fine,
  title={Fine-grained expressivity of graph neural networks},
  author={B{\"o}ker, Jan and Levie, Ron and Huang, Ningyuan and Villar, Soledad and Morris, Christopher},
  journal={Advances in Neural Information Processing Systems},
  volume={36},
  pages={46658--46700},
  year={2023}
}

@inproceedings{indri2026privacy,
  title={On the trade-off between expressivity and privacy in graph representation learning},
  author={Indri, Patrick and Drucks, Tamara and G{\"a}rtner, Thomas},
  booktitle={The Fourteenth International Conference on Learning Representations},
  year = {2026}
}

@article{kummer2025relationship,
  title={On the relationship between robustness and expressivity of graph neural networks},
  author={Kummer, Lorenz and Gansterer, Wilfried N and Kriege, Nils M},
  journal={arXiv preprint arXiv:2504.13786},
  year={2025}
}

@article{xu2018powerful,
  title={How powerful are graph neural networks?},
  author={Xu, Keyulu and Hu, Weihua and Leskovec, Jure and Jegelka, Stefanie},
  journal={arXiv preprint arXiv:1810.00826},
  year={2018}
}

@misc{zhang_beyond_2024,
    title = {Beyond {Weisfeiler}-{Lehman}: {A} {Quantitative} {Framework} for {GNN} {Expressiveness}},
    shorttitle = {Beyond {Weisfeiler}-{Lehman}},
    url = {http://arxiv.org/abs/2401.08514},
    doi = {10.48550/arXiv.2401.08514},
    language = {en},
    urldate = {2026-04-26},
    publisher = {arXiv},
    author = {Zhang, Bohang and Gai, Jingchu and Du, Yiheng and Ye, Qiwei and He, Di and Wang, Liwei},
    month = jan,
    year = {2024},
    note = {arXiv:2401.08514 [cs]},
}

@inproceedings{chen2022weisfeiler,
  title={Weisfeiler-lehman meets gromov-Wasserstein},
  author={Chen, Samantha and Lim, Sunhyuk and M{\'e}moli, Facundo and Wan, Zhengchao and Wang, Yusu},
  booktitle={International Conference on Machine Learning},
  pages={3371--3416},
  year={2022},
  organization={PMLR}
}

@article{chen2019equivalence,
  title={On the equivalence between graph isomorphism testing and function approximation with gnns},
  author={Chen, Zhengdao and Villar, Soledad and Chen, Lei and Bruna, Joan},
  journal={Advances in neural information processing systems},
  volume={32},
  year={2019}
}

@article{chuang2022tree,
  title={Tree mover's distance: Bridging graph metrics and stability of graph neural networks},
  author={Chuang, Ching-Yao and Jegelka, Stefanie},
  journal={Advances in Neural Information Processing Systems},
  volume={35},
  pages={2944--2957},
  year={2022}
}

@article{zaheer2017deep,
  title={Deep sets},
  author={Zaheer, Manzil and Kottur, Satwik and Ravanbakhsh, Siamak and Poczos, Barnabas and Salakhutdinov, Russ R and Smola, Alexander J},
  journal={Advances in neural information processing systems},
  volume={30},
  year={2017}
}

@article{balan2025permutation,
  title={Permutation-invariant representations with applications to graph deep learning},
  author={Balan, Radu and Haghani, Naveed and Singh, Maneesh},
  journal={Applied and Computational Harmonic Analysis},
  pages={101798},
  year={2025},
  publisher={Elsevier}
}

@inproceedings{li2019graph,
  title={Graph matching networks for learning the similarity of graph structured objects},
  author={Li, Yujia and Gu, Chenjie and Dullien, Thomas and Vinyals, Oriol and Kohli, Pushmeet},
  booktitle={International conference on machine learning},
  pages={3835--3845},
  year={2019},
  organization={PMLR}
}

@article{oono2019graph,
  title={Graph neural networks exponentially lose expressive power for node classification},
  author={Oono, Kenta and Suzuki, Taiji},
  journal={arXiv preprint arXiv:1905.10947},
  year={2019}
}

@article{buterez2022graph,
  title={Graph neural networks with adaptive readouts},
  author={Buterez, David and Janet, Jon Paul and Kiddle, Steven J and Oglic, Dino and Li{\`o}, Pietro},
  journal={Advances in Neural Information Processing Systems},
  volume={35},
  pages={19746--19758},
  year={2022}
}

@article{mossel2020seeded,
  title={Seeded graph matching via large neighborhood statistics},
  author={Mossel, Elchanan and Xu, Jiaming},
  journal={Random Structures \& Algorithms},
  volume={57},
  number={3},
  pages={570--611},
  year={2020},
  publisher={Wiley Online Library}
}

@article{maron2019provably,
  title={Provably powerful graph networks},
  author={Maron, Haggai and Ben-Hamu, Heli and Serviansky, Hadar and Lipman, Yaron},
  journal={Advances in neural information processing systems},
  volume={32},
  year={2019}
}

@article{huang2023stability,
  title={On the stability of expressive positional encodings for graphs},
  author={Huang, Yinan and Lu, William and Robinson, Joshua and Yang, Yu and Zhang, Muhan and Jegelka, Stefanie and Li, Pan},
  journal={arXiv preprint arXiv:2310.02579},
  year={2023}
}

@article{kipf2016semi,
  title={Semi-supervised classification with graph convolutional networks},
  author={Kipf, Thomas N and Welling, Max},
  journal={arXiv preprint arXiv:1609.02907},
  year={2016}
}

@article{gama2020stability,
  title={Stability properties of graph neural networks},
  author={Gama, Fernando and Bruna, Joan and Ribeiro, Alejandro},
  journal={IEEE Transactions on Signal Processing},
  volume={68},
  pages={5680--5695},
  year={2020},
  publisher={IEEE}
}

@inproceedings{kenlay2021interpretable,
  title={Interpretable stability bounds for spectral graph filters},
  author={Kenlay, Henry and Thanou, Dorina and Dong, Xiaowen},
  booktitle={International conference on machine learning},
  pages={5388--5397},
  year={2021},
  organization={PMLR}
}

@article{zhang2025stability,
  title={On the Stability of Graph Convolutional Neural Networks: A Probabilistic Perspective},
  author={Zhang, Ning and Kenlay, Henry and Zhang, Li and Cucuringu, Mihai and Dong, Xiaowen},
  journal={arXiv preprint arXiv:2506.01213},
  year={2025}
}

@article{srinivasan2019equivalence,
  title={On the equivalence between positional node embeddings and structural graph representations},
  author={Srinivasan, Balasubramaniam and Ribeiro, Bruno},
  journal={arXiv preprint arXiv:1910.00452},
  year={2019}
}

@inproceedings{pedarsani2011privacy,
  title={On the privacy of anonymized networks},
  author={Pedarsani, Pedram and Grossglauser, Matthias},
  booktitle={Proceedings of the 17th ACM SIGKDD international conference on Knowledge discovery and data mining},
  pages={1235--1243},
  year={2011}
}

@article{cullina2017exact,
  title={Exact alignment recovery for correlated Erd$\backslash$H $\{$o$\}$ sR$\backslash$'enyi graphs},
  author={Cullina, Daniel and Kiyavash, Negar},
  journal={arXiv preprint arXiv:1711.06783},
  year={2017}
}

@article{togninalli2019wasserstein,
  title={Wasserstein weisfeiler-lehman graph kernels},
  author={Togninalli, Matteo and Ghisu, Elisabetta and Llinares-L{\'o}pez, Felipe and Rieck, Bastian and Borgwardt, Karsten},
  journal={Advances in neural information processing systems},
  volume={32},
  year={2019}
}

@article{barak2019nearly,
  title={(Nearly) efficient algorithms for the graph matching problem on correlated random graphs},
  author={Barak, Boaz and Chou, Chi-Ning and Lei, Zhixian and Schramm, Tselil and Sheng, Yueqi},
  journal={Advances in Neural Information Processing Systems},
  volume={32},
  year={2019}
}

@article{wu2023testing,
  title={Testing correlation of unlabeled random graphs},
  author={Wu, Yihong and Xu, Jiaming and Yu, Sophie H},
  journal={The Annals of Applied Probability},
  volume={33},
  number={4},
  pages={2519--2558},
  year={2023},
  publisher={Institute of Mathematical Statistics}
}

@article{sokolic2017robust,
  title={Robust large margin deep neural networks},
  author={Sokoli{\'c}, Jure and Giryes, Raja and Sapiro, Guillermo and Rodrigues, Miguel RD},
  journal={IEEE Transactions on Signal Processing},
  volume={65},
  number={16},
  pages={4265--4280},
  year={2017},
  publisher={IEEE}
}

@inproceedings{ganassali2020tree,
  title={From tree matching to sparse graph alignment},
  author={Ganassali, Luca and Massouli{\'e}, Laurent},
  booktitle={Conference on Learning Theory},
  pages={1633--1665},
  year={2020},
  organization={PMLR}
}

@article{mao2024testing,
  title={Testing network correlation efficiently via counting trees},
  author={Mao, Cheng and Wu, Yihong and Xu, Jiaming and Yu, Sophie H},
  journal={The Annals of Statistics},
  volume={52},
  number={6},
  pages={2483--2505},
  year={2024},
  publisher={Institute of Mathematical Statistics}
}
%%%%%%%%%%%%%%%%%%%%%%%%%%%%%%%%%%%%%%%%%%%%%%%%%%%%%%%%%%%%

\appendix

% \section{Technical appendices and supplementary material}
% \input{sec/related}

\clearpage
\section{Summary of notations}

\begin{longtable}{c l}
\toprule
Notation & Definition \\
\midrule\midrule

\multicolumn{2}{l}{\textit{Graph basics}} \\[2pt]
$G = (\mathcal{V}, \mathcal{E})$ & Graph with node set $\mathcal{V}$ and edge set $\mathcal{E}$ \\
$n$ & Number of nodes, $n = |\mathcal{V}|$ \\
$[n]$ & Index set $\{1, 2, \ldots, n\}$ \\
$A$ & Adjacency matrix of a graph, $A \in \{0,1\}^{n \times n}$ \\
$G_A$ & Unlabeled graph represented by adjacency matrix $A$ \\
$d(A,A')$ & Labeled graph distance, $\|A-A'\|_1$ \\
$d(G_A,G_{A'})$ & Unlabeled graph distance, $\min_{P\in\mathcal{P}_n}\|A-PA'P^\top\|_1$ \\[6pt]

\midrule
\multicolumn{2}{l}{\textit{Permutations}} \\[2pt]
$\mathcal{S}_n$ & Permutation group on $[n]$ \\
$\mathcal{P}_n$ & Set of $n\times n$ permutation matrices \\
$\pi$ & Permutation on nodes, $\pi : [n] \to [n]$ \\
$\pi_{\mathrm{id}}$ & Identity permutation \\
$P$ & Permutation matrix associated with $\pi$; $P_{\pi(i),i}=1$ for all $i$ \\
$I_n$ & Identity matrix (permutation matrix of $\pi_{\mathrm{id}}$) \\
$PAP^\top$ & Relabeling of graph $A$ by $i \mapsto \pi(i)$ \\[6pt]

\midrule
\multicolumn{2}{l}{\textit{Graph symmetry and noisy isomorphism}} \\[2pt]
$\mathrm{Aut}(A)$ & Automorphism group of $A$: $\{P\in\mathcal{P}_n : A=PAP^\top\}$ \\
$i \simeq j$ & Automorphically equivalent nodes \\
$\mathcal{O}_k$ & $k$-th automorphism orbit of $A$ \\
$\mathcal{H}_A$ & Set of permutations preserving every orbit of $A$ \\
$A \simeq A'$ & Isomorphic graphs (equivalently, $G_A=G_{A'}$) \\
$\NIA$ & Alignment-preserving neighborhood of labeled graph $A$ \\
$\mathcal{N}(G_A)$ & Noisy-isomorphic neighborhood of unlabeled graph $G_A$ \\
$F$ & Perturbed edge set, $\mathcal{E}(A)\triangle\mathcal{E}(A')$ \\
$D_P$ & Distinguishing edge set, $\mathcal{E}(A)\triangle\mathcal{E}(PAP^\top)$ \\
$\delta_A$ & Structural alignment margin, $\min_{P\notin\mathrm{Aut}(A)}\|A-PAP^\top\|_1$ \\[6pt]

\midrule
\multicolumn{2}{l}{\textit{GNN representations}} \\[2pt]
$f(A)$ & Node-level GNN representation, $f(A)\in\mathbb{R}^{n\times d}$ \\
$[f(A)]_i$ & Representation of node $i$ \\
$g$ & Permutation-invariant graph readout / pooling function \\
$g\circ f(A)$ & Graph-level representation of $A$ \\
$d_W(X,Y)$ & Multiset distance, $\min_{P\in\mathcal{P}_n}\|X-PY\|_1$ \\[6pt]

\midrule
\multicolumn{2}{l}{\textit{Robustness quantities}} \\[2pt]
$\gamma_{f,A}$ & Inter-orbit margin: $\min_{i\not\simeq j}\|[f(A)]_i-[f(A)]_j\|_1$ \\
$\gamma_{f(A)}$ & Model-based margin: $\min_{[f(A)]_i\neq[f(A)]_j}\|[f(A)]_i-[f(A)]_j\|_1$ \\
$\gamma_{f(A),T}$ & Task-aware margin: $\min_{y_i\neq y_j}\|[f(A)]_i-[f(A)]_j\|_1$ \\
% $\eta_{f,A}$ & Inter-graph margin: $\inf_{G_B\notin\NIG}d_W(f(A),f(B))$ \\
$L_A$ & Local stability constant of the node encoder $f$ \\
$c,\,C$ & Lower and upper bi-Lipschitz constants of readout $g$ \\[6pt]
% $r_A^*$ & Certified graph-level robustness radius \\[6pt]

\midrule
\multicolumn{2}{l}{\textit{Norms}} \\[2pt]
$\|\cdot\|_1$ & Entrywise $\ell_1$ norm for vectors and matrices \\
$\|\cdot\|_2$ & Euclidean norm for vectors \\
$\|\cdot\|_F$ & Frobenius norm for matrices \\

\bottomrule
\caption{Summary of notation.}
\label{tab:sumNot}
\end{longtable}

\section{Examples of noisy-isomorphic neighbors}
\label{appx:example}
 
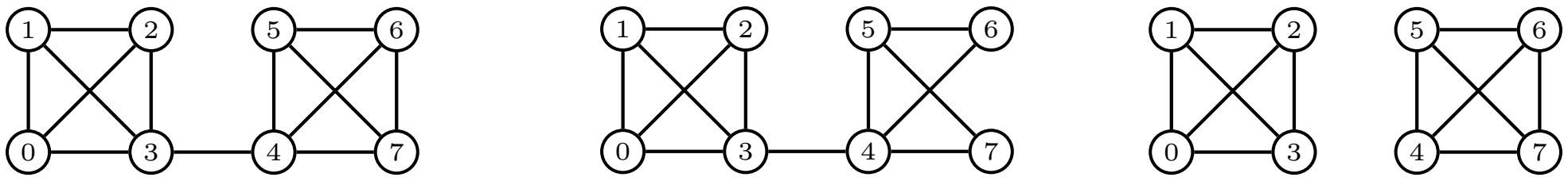
\begin{figure}[h]
\centering
% First subfigure: Source graph
\begin{subfigure}[b]{0.32\textwidth}
\centering
\begin{tikzpicture}[scale=0.68, baseline=(current bounding box.center)]
  % Left clique K4
  \node[vn] (a0) at (0,0)     {$0$};
  \node[vn] (a1) at (0,1.5)   {$1$};
  \node[vn] (a2) at (1.5,1.5) {$2$};
  \node[vn] (a3) at (1.5,0)   {$3$};

  % Right clique K4
  \node[vn] (b0) at (3,0)   {$4$};
  \node[vn] (b1) at (3,1.5) {$5$};
  \node[vn] (b2) at (4.5,1.5)   {$6$};
  \node[vn] (b3) at (4.5,0)     {$7$};

  % Edges of left K4
  \draw[ed] (a0)--(a1) (a0)--(a2) (a0)--(a3)
            (a1)--(a2) (a1)--(a3) (a2)--(a3);

  % Edges of right K4
  \draw[ed] (b0)--(b1) (b0)--(b2) (b0)--(b3)
            (b1)--(b2) (b1)--(b3) (b2)--(b3);

  % Bridge
  \draw[ed] (a3)--(b0);
\end{tikzpicture}
\caption{Source graph $A$}
\label{fig:source}
\end{subfigure}
\hfill
% Second subfigure: Modified graph
\begin{subfigure}[b]{0.32\textwidth}
\centering
\begin{tikzpicture}[scale=0.68, baseline=(current bounding box.center)]
  % Left clique K4
  \node[vn] (a0) at (0,0)     {$0$};
  \node[vn] (a1) at (0,1.5)   {$1$};
  \node[vn] (a2) at (1.5,1.5) {$2$};
  \node[vn] (a3) at (1.5,0)   {$3$};

  % Right clique K4
  \node[vn] (b0) at (3,0)   {$4$};
  \node[vn] (b1) at (3,1.5) {$5$};
  \node[vn] (b2) at (4.5,1.5)   {$6$};
  \node[vn] (b3) at (4.5,0)     {$7$};

  % Edges of left K4
  \draw[ed] (a0)--(a1) (a0)--(a2) (a0)--(a3)
            (a1)--(a2) (a1)--(a3) (a2)--(a3);

  % Edges of right K4
  \draw[ed] (b0)--(b1) (b0)--(b2) (b0)--(b3)
            (b1)--(b2) (b1)--(b3) ;
  % Bridge removed
  \draw[ed] (a3)--(b0);
\end{tikzpicture}
\caption{$A' \in \mathcal{N}(A)$}
\label{fig:neighbor}
\end{subfigure}
\begin{subfigure}[b]{0.32\textwidth}
\centering
\begin{tikzpicture}[scale=0.68, baseline=(current bounding box.center)]
  % Left clique K4
  \node[vn] (a0) at (0,0)     {$0$};
  \node[vn] (a1) at (0,1.5)   {$1$};
  \node[vn] (a2) at (1.5,1.5) {$2$};
  \node[vn] (a3) at (1.5,0)   {$3$};

  % Right clique K4
  \node[vn] (b0) at (3,0)   {$4$};
  \node[vn] (b1) at (3,1.5) {$5$};
  \node[vn] (b2) at (4.5,1.5)   {$6$};
  \node[vn] (b3) at (4.5,0)     {$7$};

  % Edges of left K4
  \draw[ed] (a0)--(a1) (a0)--(a2) (a0)--(a3)
            (a1)--(a2) (a1)--(a3) (a2)--(a3);

  % Edges of right K4
  \draw[ed] (b0)--(b1) (b0)--(b2) (b0)--(b3)
            (b1)--(b2) (b1)--(b3) (b2)--(b3);

  % Bridge removed
  % \draw[ed] (a3)--(b0);
\end{tikzpicture}
\caption{$B \notin \mathcal{N}(A)$}
\end{subfigure}
\caption{The source barbell graph and modified graphs with one edge edit.}
\label{fig:barbell_comparison}
\end{figure}

\begin{table}[t]
  \centering
  \small
  \setlength{\tabcolsep}{5pt}
  \renewcommand{\arraystretch}{1.25}
  %  col 1: row-label  |  cols 2-5: one per graph
  \begin{tabular}{@{} L{1.55cm} C{2.5cm} C{2.5cm} C{2.5cm} C{2.5cm} @{}}
 
    % ============================================================
    % TITLE ROW
    % ============================================================
    \toprule
    &
    \makecell{$A$\\[1pt]\footnotesize original graph} &
    \makecell{$A' \in \mathcal{N}(A)$\\[1pt]\footnotesize edit 1 edge} &
    \makecell{$B \not\in \mathcal{N}(A) $\\[1pt]\footnotesize edit 5 edges} &
    \makecell{$C \not \in \mathcal{N}(A)$\\[1pt]\footnotesize edit 10 edges}
    \\
    \midrule
 
    % ============================================================
    % FIGURE ROW
    % ============================================================
    Graph &
    % -- G: star K_{1,6}
   \begin{tikzpicture}[scale=0.68, baseline=(current bounding box.center)]
  \node[vn] (c)   at (0,0)      {$0$};
  \node[vn]     (s0)  at (  0:1.2)  {$1$};
  \node[vn]     (s60) at ( 60:1.2)  {$2$};
  \node[vn]     (s120) at (120:1.2) {$3$};
  \node[vn]     (s180) at (180:1.2) {$4$};
  \node[vn]     (s240) at (240:1.2) {$5$};
  \node[vn]     (s300) at (300:1.2) {$6$};
  \draw[ed] (c)--(s0) (c)--(s60) (c)--(s120)
            (c)--(s180) (c)--(s240) (c)--(s300);
\end{tikzpicture}
    &
    % -- G': perturbed (one edge removed)
   \begin{tikzpicture}[scale=0.68, baseline=(current bounding box.center)]
  \node[vn] (c)    at (0,0)      {$0$};
  \node[vn] (p0)   at (  0:1.2)  {$1$};
  % \draw[ed-rm] (c) -- (p0);
  \node[vn]     (p60)  at ( 60:1.2)  {$2$};
  \node[vn]     (p120) at (120:1.2)  {$3$};
  \node[vn]     (p180) at (180:1.2)  {$4$};
  \node[vn]     (p240) at (240:1.2)  {$5$};
  \node[vn]     (p300) at (300:1.2)  {$6$};
  \draw[ed] (c)--(p60) (c)--(p120) (c)--(p180)
            (c)--(p240) (c)--(p300);
\end{tikzpicture}
    &
    % -- G'': bowtie (non-isomorphic to G)
    \begin{tikzpicture}[scale=0.68, baseline=(current bounding box.center)]
   \node[vn] (c)    at (0,0)      {$0$};
  \node[vn] (p0)   at (  0:1.2)  {$1$};
  % \draw[ed-rm] (c) -- (p0);
  \node[vn]     (p60)  at ( 60:1.2)  {$2$};
  \node[vn]     (p120) at (120:1.2)  {$3$};
  \node[vn]     (p180) at (180:1.2)  {$4$};
  \node[vn]     (p240) at (240:1.2)  {$5$};
  \node[vn]     (p300) at (300:1.2)  {$6$};
  \draw[ed] (p180)--(p240);
  \draw[ed] (c)--(p120) (c)--(p180) (p180)--(p120);
  \draw[ed] (c)--(p240)  ;
\end{tikzpicture}
    &
    % -- G_rand: caterpillar tree
        \begin{tikzpicture}[scale=0.68, baseline=(current bounding box.center)]
   \node[vn] (c)    at (0,0)      {$0$};
  \node[vn] (p0)   at (  0:1.2)  {$1$};
  % \draw[ed-rm] (c) -- (p0);
  \node[vn]     (p60)  at ( 60:1.2)  {$2$};
  \node[vn]     (p120) at (120:1.2)  {$3$};
  \node[vn]     (p180) at (180:1.2)  {$4$};
  \node[vn]     (p240) at (240:1.2)  {$5$};
  \node[vn]     (p300) at (300:1.2)  {$6$};
  \draw[ed] (p60)--(p120) (p0)--(p120); 
  \draw[ed] (p0)--(p60) (c)--(p180) (p180)--(p120);
  \draw[ed] (p180)--(p240) (c)--(p300) (p300)--(p240);
\end{tikzpicture}
    \\
    \midrule
    Node rep.\ $f(v) = d_v$ &
    $\begin{pmatrix} 6\;1\;1\;1\;1\;1\;1 \end{pmatrix}^T$&
    $\begin{pmatrix} {5}\;{0}\;{1}\;{1}\;{1}\;{1}\;{1} \end{pmatrix}^T$ &
    $\begin{pmatrix} {3}\;{0}\;{0}\;{2}\;{3}\;{2}\;{0} \end{pmatrix}^T$ &
    $\begin{pmatrix} {2}\;{2}\;{2}\;{3}\;{3}\;{2}\;{2} \end{pmatrix}^T$ 
    % \colvec{5}{0}{1}{1}{1}{1}{1} &
    % \colvec{3}{0}{0}{2}{3}{2}{0} &
    % \colvec{2}{2}{2}{3}{3}{2}{2}
    \\
    \midrule
 
    % ============================================================
    % GRAPH-LEVEL EMBEDDING ROWS
    % ============================================================
    Mean pool &
    $\tfrac{12}{7}$ &
    $\tfrac{10}{7}$ &
   $\tfrac{10}{7}$ &
    $\tfrac{16}{7}$
    \\[2pt]
    % \rowcolor{rowgreen}
    $\sum_v \phi(d_v)$ &
    $0$ & $-1$ & $7$ & $16$
    \\
    \bottomrule
  \end{tabular}
 \vspace{1mm}
  \caption{Toy example illustrating representations of a graph $A$ and three graphs $A', B, C$ with increasing structural perturbations.
    Graph-level representations are obtained via permutation-invariant pooling functions: mean pooling and $\sum_v \phi(d_v)$ where $d_v$ is the degree of node $v$ and 
    $\phi(x) = -1$ if $x\leq1$, else $x$.  
    Mean pooling maps the structurally distinct graphs $A'$ and $B$
    to the same scalar.
    The $\phi$-sum pooling correctly separates all graphs, while keeping the embedding of the ``star-like'' $A'$ close to that of $A$.}
  \label{tab:toy-example}
\end{table}

\begin{figure}[h]
    \centering
    \includegraphics[width=.9\linewidth]{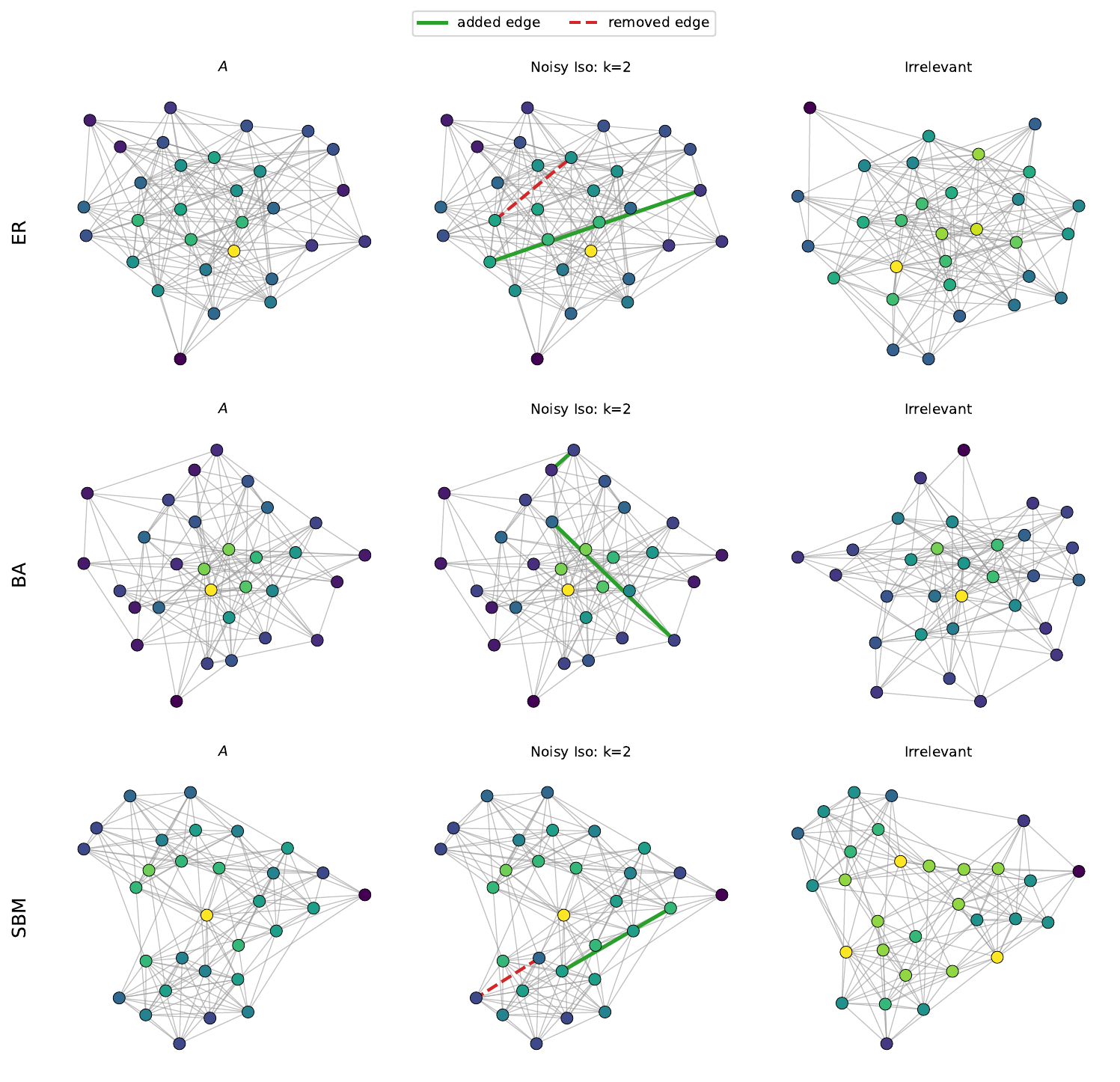}
    \caption{Examples of approximate noisy isomorphisms generated from Erdős–Rényi (ER), Barabási–Albert (BA), and stochastic block model (SBM) graphs. As exact verification of noisy isomorphism via exhaustive permutation search is computationally expensive, we use small and random edge perturbations as a practical proxy.}
    \label{fig:examples_random_G}
\end{figure}

% \begin{figure}[htpb]
%     \begin{subfigure}[b]{\textwidth}
%     \centering
%     \includegraphics[width=\linewidth]{fig/example_ER.pdf}
%     \caption{The source Erdos-Reyni grah, perturbed graph and independely sampled graph}
%     \label{fig:example_ER}
%     \end{subfigure}
%     \begin{subfigure}[b]{\textwidth}
%     \centering
%     \includegraphics[width=\linewidth]{fig/example_BA.pdf}
%     \caption{The source Erdos-Reyni grah, perturbed graph and independely sampled graph}
%     \label{fig:example_BA}
%     \end{subfigure}
%     \begin{subfigure}[b]{\textwidth}
%     \centering
%     \includegraphics[width=\linewidth]{fig/example_SBM.pdf}
%     \caption{The source Erdos-Reyni grah, perturbed graph and independely sampled graph}
%     \label{fig:example_SBM}
%     \end{subfigure}
%     \caption{Examples from random graph models. Note that here we used small and random perturbation to generate proxiy for noisy isomorphism, becase exact checking for noisy isomorphism by brute force is computational expensive hence using proxy.}
% \end{figure}
\section{Proof details}
\label{appx:proof}
\subsection{Proof for Proposition~\ref{prop:noisy-edge}}
\propEdg*
\begin{proof}
For simple undirected graphs,
we have $\|A-A'\|_1=2|F|$. Moreover, by associativity of symmetric difference, we have
\[
    \mathcal{E}(PAP^\top)\triangle \mathcal{E}(A')
    = \big(\mathcal{E}(PAP^\top)\triangle \mathcal{E}(A)\big) \triangle \big(\mathcal{E}(A)\triangle \mathcal{E}(A')\big) = D_P\triangle F.
\]
Using the identity
$|X\triangle Y|=|X|+|Y|-2|X\cap Y|$,
we obtain
\begin{align*}
&\frac12\left(
    \|PAP^\top-A'\|_1-\|A-A'\|_1
    \right) 
    \\&=   |D_P\Delta F| - |F||
    \\&= |D_P| + |F| - 2|D_P\cap F| -  |F| 
    \\& =|D_P|-2|D_P\cap F|.
\end{align*}
Thus, the ground-truth alignment has strictly lower cost
than $P$ if and only if
$|D_P\cap F|<|D_P|/2$.
Requiring this to be hold for all
$P\notin\operatorname{Aut}(A)$
establishes the result in \eqref{eq:noisy-edge-condition}.
\end{proof}
\subsection{Proof for Proposition~\ref{prop:small-perturbation}}
\propRad*

\begin{proof}
For any $P\notin\operatorname{Aut}(A)$,
the triangle inequality gives
\[
\begin{aligned}
    \|PAP^\top-A'\|_1
    &\geq \|PAP^\top-A\|_1-\|A-A'\|_1\\
    &\geq \delta_A-d(A,A')\\
    &\geq \delta_A-1/2\delta_A\\
    &>d(A,A') = \|A-A'\|_1.
\end{aligned}
\]
Therefore, condition~\eqref{eq:sufficient} implies that the identity alignment is strictly better than every alternative alignment outside
$\operatorname{Aut}(A)$, further implying $A'\in\mathcal N(A)$.
\end{proof}
\subsection{Proof for Proposition~\ref{prop:noisy-aut}}
\propAut*
\begin{proof}
Consider any $Q\in\operatorname{Aut}(A')$.
Since $QA'Q^\top=A'$, permutation invariance of the
entrywise $\ell_1$ norm gives
\[
\|QAQ^\top-A'\|_1
=
\|A-Q^\top A'Q\|_1
=
\|A-A'\|_1.
\]
Thus, $Q$ achieves the same alignment cost as the
identity permutation. By the strict inequality in
Definition~\ref{def:noisy-isomorphism}, this is possible
only if $Q\in\operatorname{Aut}(A)$.
Hence
$\operatorname{Aut}(A')\subseteq\operatorname{Aut}(A)$.

Since every automorphism of $A'$ is also an automorphism
of $A$, any two nodes belonging to the same orbit of
$A'$ must belong to the same orbit of $A$.
\end{proof}

\subsection{Proof of Theorem~\ref{prop:robust-node}}
\label{appx:proof-robustNode}
\robustNode*
\begin{proof}
Recall that $\mathcal{H}_A
=\{P\in\mathcal{P}_n:P(O_k)=O_k,\ \forall k\}$
is the set of orbit-preserving permutations and we define $\gamma_{f,A} =
\min_{i\not\simeq j}
\bigl\|[f(A)]_i-[f(A)]_j\bigr\|_1$. Here, we prove that condition~\eqref{eq:robust-node} is sufficient for the robust node-level expressivity condition~\eqref{eq:noise-node}.
i.e.
\begin{equation}
    \label{eq:pf-hypothesis}
    \|f(A) - f(A')\|_1
    \;<\;
    \gamma_{f,A}
\end{equation}
implies
\begin{equation}
    \label{eq:pf-goal}
    \|f(A) - f(A')\|_1
    \;<\;
    \min_{P \notin \mathcal{H}_A} \|Pf(A) - f(A')\|_1.
\end{equation}

\paragraph{Step 1: Sufficient condition via the triangle inequality.}
 
For any $P \notin \mathcal{H}_A$, the triangle inequality gives
\[
    \|Pf(A) - f(A')\|
    \;\geq\;
    \|Pf(A) - f(A)\| - \|f(A) - f(A')\|.
\]
Taking the minimum over all $P \notin \mathcal{H}_A$, we obtain
\begin{equation}
    \label{eq:pf-lower}
    \min_{P \notin \mathcal{H}_A}\|Pf(A) - f(A')\|
    \;\geq\;
    \min_{P \notin \mathcal{H}_A}\|Pf(A) - f(A)\|
    \;-\;
    \|f(A) - f(A')\|.
\end{equation}
Hence~\eqref{eq:pf-goal} is satisfied whenever
\[
    \|f(A) - f(A')\|
    \;<\;
    \min_{P \notin \mathcal{H}_A}\|Pf(A) - f(A)\|
    \;-\;
    \|f(A) - f(A')\|,
\]
which rearranges to the following sufficient condition
\begin{equation}
    \label{eq:pf-half}
    \|f(A) - f(A')\|
    \;<\;
    \frac{1}{2}
    \min_{P \notin \mathcal{H}_A}\|Pf(A) - f(A)\|.
\end{equation}

\paragraph{Step 2: Minimum displacement under orbit-crossing permutations.}

Here, we will prove that
\begin{equation}
    \label{eq:pf-key}
    \min_{P \notin \mathcal{H}_A}\|Pf(A) - f(A)\|
    \;=\;
    2\,\gamma_{f,A}.
\end{equation}
 
\medskip
\noindent\textit{Upper bound.}
For any pair $i\not\simeq j$, let $P_{ij}$
denote the transposition exchanging nodes $i$ and $j$.
Since $i$ and $j$ belong to distinct automorphism
orbits, $P_{ij}\notin\mathcal{H}_A$. Moreover,
\[
    \|P_{ij}f(A) - f(A)\|
    \;=\;
    2\,\bigl\|[f(A)]_i - [f(A)]_j\bigr\|.
\]
Minimizing over all such pairs $i \not\simeq j$ gives
\[
    \min_{P \notin \mathcal{H}_A}\|Pf(A) - f(A)\|
    \;\leq\;
    2\min_{i \not\simeq j} \,\bigl\|[f(A)]_i - [f(A)]_j\bigr\|
    \;=\;
    2\,\gamma_{f,A}.
\]
 
\smallskip
\noindent\textit{Lower bound.}
Consider any $P\notin\mathcal{H}_A$.
Let $P=C_1\circ\cdots\circ C_m$ be its
disjoint cycle decomposition. Since $P$ is
orbit-crossing, at least one cycle $C$ contains
nodes belonging to distinct automorphism orbits.

We denote this cycle as
$C=(i_1,\ldots,i_r)$, with $i_{r+1}=i_1$.
Because the cycle visits at least two distinct
orbits and returns to its starting node,
it must contain at least two indices $\ell$
for which $i_\ell\not\simeq i_{\ell+1}$.

By definition of $\gamma_{f,A}$, each such
cross-orbit transition satisfies
\[
\bigl\|[f(A)]_{i_{\ell+1}}
      -[f(A)]_{i_\ell}\bigr\|_1
\geq\gamma_{f,A}.
\]
Consequently,
\begin{align}
\|Cf(A)-f(A)\|_1
&=
\sum_{\ell=1}^{r}
\bigl\|[f(A)]_{i_{\ell+1}}
      -[f(A)]_{i_\ell}\bigr\|_1 \geq 2\gamma_{f,A}.
\end{align}
Since the cycles have disjoint supports and
the entrywise $\ell_1$-norm is additive,
\[
\|Pf(A)-f(A)\|_1
\geq
\|Cf(A)-f(A)\|_1
\geq 2\gamma_{f,A}.
\]
As this holds for every $P\notin\mathcal{H}_A$,
we obtain
\begin{equation}
\label{eq:pf-lower-bound}
\min_{P\notin\mathcal{H}_A}
\|Pf(A)-f(A)\|_1
\geq 2\gamma_{f,A}.
\end{equation}

Combining the upper and lower bounds establishes
\eqref{eq:pf-key}.

Finally, substituting \eqref{eq:pf-key}
into \eqref{eq:pf-half} yields
\[
\|f(A)-f(A')\|_1<\gamma_{f,A},
\]
which is precisely the hypothesis
in \eqref{eq:pf-hypothesis}, and we show that  \eqref{eq:pf-hypothesis} implies \eqref{eq:pf-goal} holds,
proving robust node-level expressivity.
\end{proof}

\subsection{Proof of Proposition~\ref{prop:orbit_f}.}
\label{appx:prop_orbit_f}
\orbitf*
\begin{proof}
    Since $G_B\notin\mathcal R(G_A)$, for every
$P\in\mathcal P_n$, there exist nodes $i,j$ such that
\[
    i\not\simeq_A j,
    \qquad
    i\simeq_{PBP^\top}j.
\]
By permutation equivariance,
\[
    [Pf(B)]_i=[Pf(B)]_j.
\]
Let $w$ denote their common representation. By the triangle inequality,
\begin{align*}
    \|f(A)-Pf(B)\|_1
    &\geq
    \|[f(A)]_i-w\|_1
    +\|[f(A)]_j-w\|_1\\
    &\geq
    \|[f(A)]_i-[f(A)]_j\|_1\\
    &\geq\gamma_{f,A}.
\end{align*}
Since this holds for every $P\in\mathcal P_n$,
minimizing over all permutations gives
\[
    d_W(f(A),f(B))\geq\gamma_{f,A}.
\]
\end{proof}

\subsection{Proof of Theorem~\ref{prop:graph-robust}}
\label{appx:proof-robustGraph}
\graphRobustExp*
\begin{proof}
For every $G_{A'}\in\mathcal N_\delta(G_A)$,
the local stability condition \eqref{eq:A1} and the upper Lipschitz bound of \eqref{eq:A2} yields
\begin{align*}
    \|g\circ f(A)-g\circ f(A')\|_1
    &\leq C d_W(f(A),f(A'))\leq CL_A\min \{\delta,\delta_A/2\}.
\end{align*}
On the other hand, for every
$G_B\notin\mathcal R(G_A)$,
the Wasserstein lower bound in Proposition~\ref{prop:orbit_f} and the lower Lipschitz bound \eqref{eq:A2} yield
\begin{align*}
    \|g\circ f(A)-g\circ f(B)\|_1
    &\geq c d_W(f(A),f(B))\geq c\gamma_{f,A}.
\end{align*}
Therefor, the desired separation of graph representations follows from $CL_A\min \{\delta,\delta_A/2\}<c\gamma_{f,A}$.
\end{proof}

\subsection{Additional details about node encoders}
\label{appx:encoder}
The stability of GNNs that learn node representations $f(A)$ has been studied extensively in prior works \cite{gama2020stability, kenlay2021interpretable, zhang2025stability, huang2023stability}. Since our stability assumption is local to $A$, it is straightforward to see that, for graphs of a fixed size, the perturbation neighborhood of $A$ is finite, and therefore every node encoder admits a finite local Lipschitz constant.  Here, we present a simple analysis to illustrate how  GNN architectures satisfy the node-encoder stability
assumption~\eqref{eq:A1} and how the associated Lipschitz
constant depends on the source graph and model parameters.

Consider a sum-aggregation MPNN of the form
\begin{align*}
    H^{(l+1)}
    = \sigma_l\left(AH^{(l)}W_l
    + H^{(l)}U_l\right),
\end{align*}
with $H^{(0)} = {1}_n$, and  each $\sigma_l$ is Lipschitz continuous with Lipschitz constant $c_l$.
Let $\|X\|_{2,\infty}=\max_i\|X_i\|_2$ denote the $\ell_{2,\infty}$ norm. For a perturbed graph $A'$, we have
\begin{align*}
    \|H'^{(l+1)}-H^{(l+1)}\|_{2,\infty}\leq c_l(D\|W_l\|_2+\|U_l\|_2)
    \|H'^{(l)}-H^{(l)}\|_{2,\infty}+ c_l\|H^{(l)}\|_{2,\infty}
    \|W_l\|_2\|A'-A\|_1,
\end{align*}
where $D$ is an upper bound on the maximum degree of the perturbed graphs.
Since $H'^{(0)}=H^{(0)}$, recursively applying
the above inequality yields
\[
    \|f(A')-f(A)\|_{2,\infty}
    \leq C_f(A)\|A'-A\|_1,
\]
for some finite constant $C_f(A)$ depending on the
source graph and the model parameters.
By norm equivalence, we have that $
\|X\|_1\leq n\sqrt d\,\|X\|_{2,\infty}$. Let \(P^\star\) achieve the optimal graph alignment. Then we have
\begin{align*}
d_W(f(A),f(A'))
&\leq\|f(A)-P^\star f(A')\|_1\\
&=\|f(A)-f(P^\star A'P^{\star\top})\|_1\\
&\leq n\sqrt d\,C_f(A)
   \|A-P^\star A'P^{\star\top}\|_1\\
&=n\sqrt d\,C_f(A)d(G_A,G_{A'}).
\end{align*}
which establishes~\eqref{eq:A1}.

\subsection{Additional details about readout functions}
\label{appx:readout}

Permutation invariant multiset functions are important building block for learning with multiset \cite{zaheer2017deep} and graphs \cite{buterez2022graph}. A key property for our purposes is bi-Lipschitz continuity with respect to the Wasserstein
distance, which ensures that the readout preserves both the stability and separation of node representation multisets. 
Here, we illustrate how sort-based readout functions  satisfy assumption~\eqref{eq:A2}, building on the results of \cite{balan2025permutation}.

Let $X\in\mathbb{R}^{n\times d}$ denote a matrix of node representations, and let  $M\in\mathbb{R}^{d\times D}$.  Consider the sort-based readout
\[
    g_M(X)
    =
    \operatorname{vec}
    \big(\operatorname{sort}_{\mathrm{col}}(XM)\big),
\]
where $\operatorname{sort}_{\mathrm{col}}$ sorts each 
column independently and $\operatorname{vec}$ 
vectorizes the resulting matrix. By construction, 
$g_M$ is permutation invariant, i.e., 
$g_M(PX)=g_M(X)$ for all $P\in\mathcal{P}_n$.

\begin{lemma}[Adapted from Theorem 3.10 of 
\cite{balan2025permutation}]
\label{lem:sort_bilip}
Let $D=1+(d-1)n!$ and let 
$M\in\mathbb{R}^{d\times D}$ be a full-spark matrix, 
i.e., every subset of $d$ columns of $M$ is linearly 
independent. Then, for all 
$X,Y\in\mathbb{R}^{n\times d}$,
\[
    c\,d_W(X,Y)
    \leq
    \|g_M(X)-g_M(Y)\|_1
    \leq
    C\,d_W(X,Y),
\]
where $c=\frac{a_0}{\sqrt{nd}}$,  and $C=\sqrt{nD}\,b_0$,
with
\[
    a_0=
    \min_{\substack{J\subseteq[D]\\ |J|=d}}
    \sigma_{\min}(M_{[:,J]}),
    \qquad
    b_0=\sigma_{\max}(M).
\]
Here, $M_{[:,J]}$ denotes the submatrix formed by 
the columns of $M$ indexed by $J$.
\end{lemma}

Lemma~\ref{lem:sort_bilip} demonstrates the existence of permutation-invariant readout functions satisfying  assumption~\eqref{eq:A2}. Although the above construction  requires a large number of projection directions $D$, \cite{balan2025permutation} further show that the  resulting representation can be compressed through  a generic linear map into $\mathbb{R}^{2nd}$ while  preserving bi-Lipschitz continuity.

\section{Numerical simulations}
\label{appx:simulation}
We conduct numerical simulations to examine whether our proposed noisy-isomorphic neighborhoods in Definition~\ref{def:noisy-isomorphism} are more likely to contain perturbed copies of a source graph than independently sampled graphs.

\textbf{Setup.} We sample graph pairs from the following two settings:
\begin{itemize}
    \item [(i)] Sample correlated pairs, where $A'$ is obtained by randomly flipping $k\in\{1,2,3\}$ edges of a source graph $A$
    \item [(ii)] Sample independent pairs, where $A$ and $A'$ are sampled independently from the same random graph model.
\end{itemize}

We test on three random graph models: 
Erd\H{o}s--R\'enyi (ER) with $p=0.5$,
Barab\'asi--Albert (BA) with $m=2$, and
a two-block stochastic block model (SBM)
with $p_{\mathrm{in}}=0.7$ and
$p_{\mathrm{out}}=0.2$.
For each model and setting, we sample 500 graph pairs and compute the proportion satisfying the labeled and unlabeled noisy-isomorphism criteria in \eqref{eq:noisy-iso} and \eqref{eq:noisy-neighborhood-graph}. We restrict our simulations to small graphs ($n=8$), as evaluating these criteria by exhaustively enumerating node permutations requires considering up to $n!$ permutations. We report the simulation results  in Table~\ref{tab:simulation}.

\begin{table}[h]
\centering
\caption{Percentage of graph pairs satisfying the
labeled and unlabeled noisy-isomorphism criteria
(500 pairs per setting).}
\label{tab:simulation}
\small
\begin{tabular}{llcc}
\toprule
Model & Graph pairs & Labeled (\%) & Unlabeled (\%) \\
\midrule
ER  & 1-flip       & 71.0 & 71.0 \\
    & 2-flip       & 37.8 & 39.6 \\
    & 3-flip       & 13.8 & 18.8 \\
    & Independent  &  0.0 &  9.0 \\
\midrule
BA  & 1-flip       & 71.4 & 71.4 \\
    & 2-flip       & 40.0 & 41.4 \\
    & 3-flip       & 16.4 & 20.6 \\
    & Independent  &  0.0 & 12.2 \\
\midrule
SBM & 1-flip       & 69.2 & 69.2 \\
    & 2-flip       & 32.4 & 34.6 \\
    & 3-flip       & 14.0 & 20.4 \\
    & Independent  &  0.0 &  9.8 \\
\bottomrule
\end{tabular}
\end{table}

Across all three graph models, we observe that perturbed graph pairs satisfy the noisy-isomorphism criteria substantially more often than independent pairs.
These results suggest that noisy-isomorphic neighborhoods capture a meaningful distinction between structurally correlated and independent graph pairs. They also illustrate that the criterion becomes harder to satisfy as the number of edge perturbations increases and correlation becomes weaker.

\section{Experimental details}
\label{appx:exp}
\subsection{Node alignment: dataset and training scheme}
\paragraph{Task.} We study node alignment under edge perturbations using a Siamese GNN encoder. Given a graph $G$ and a perturbed copy $G'$ (obtained by flipping $k$ edges), the model maps both to node embeddings and recovers the latent node correspondence via the Hungarian algorithm on pairwise embedding distances.

\paragraph{Synthetic graph families.} We consider four random graph models, all with $n = 30$ nodes. The parameters are chosen so that every family has a mean degree of about $12$:
\begin{itemize}
    \item \textbf{Erd\H{o}s--R\'enyi (ER):} each edge is included independently with probability $p = 0.4$, giving about 173 edges per graph (mean degree $\approx 11.5$).
    \item \textbf{Barab\'asi--Albert (BA):} preferential attachment where each new node connects to $m = 6$ existing nodes. This gives exactly 144 edges (mean degree $9.6$) and a heavy-tailed degree distribution.
    \item \textbf{Stochastic block model (SBM):} three blocks of 10 nodes each. The edge probability is $p_{\text{in}} = 0.9$ within a block and $p_{\text{out}} = 0.2$ across blocks, giving about 181 edges per graph (mean degree $\approx 12.1$).
    \item \textbf{Watts–Strogatz (WS):} a ring lattice where each node has degree $k = 12$, with each edge rewired with probability $0.1$. This gives 180 edges (mean degree $12$) and small-world structure.
\end{itemize}

\paragraph{ENZYMES dataset.} We use the ENZYMES benchmark from the TU Graph Classification repository. The dataset contains 600 graphs representing protein tertiary structures, categorised into six enzyme classes. We discard graphs with fewer than 5 nodes, which leaves 597 graphs. 
We make a fixed graph-level split with 80\% of the graphs (478) for training and 20\% (119) for testing.

\paragraph{Node features.} For all families, including ENZYMES, each node receives the constant feature $1$. The original ENZYMES node attributes are discarded, so all expressivity comes from graph topology rather than from pre-computed node labels.

\paragraph{Perturbations.} A perturbed graph $A'$ is obtained by flipping $k$ node pairs chosen uniformly at random from the upper triangle of $A$. Each flip adds the edge if it is absent and removes it if it is present. We evaluate $k \in \{0, 1, 2, 3, 4, 5, 6, 8\}$.

% \paragraph{Model} The encoder is a GIN (\cite{xu2018powerful}) with $L$ layers, hidden dimension 64, and output embedding dimension 32. Each GIN layer uses a two-layer MLP ($\text{Linear} \to \text{ReLU} \to \text{Linear}$) with learnable $\varepsilon$, followed by batch normalisation and ReLU. Output embeddings are $\ell_2$-normalised onto the unit hypersphere, so all pairwise distances lie in $[0, 2]$.

\paragraph{Models.} We study two message-passing architectures, GIN and GCN, each with depth $L \in \{3, 4, 5, 6\}$. Hidden layers have width 64 and the output embedding has dimension 32. In GIN, each layer aggregates neighbors by summation with a learnable $\epsilon$ and then applies a two-layer MLP (Linear--ReLU--Linear). GCN layers use symmetric degree-normalized aggregation. In both models, every layer is followed by batch normalization and a ReLU. The final node embeddings are $\ell_2$-normalized onto the unit hypersphere.

\paragraph{Siamese training framework.}
\label{appx:siamese}
We train a single GNN encoder $f$ to produce well-separated node embeddings $z_i = [f(A)]_i$, which are $\ell_2$-normalized. Our framework is Siamese: the encoder is applied to a graph and to its perturbed copy, and a triplet margin loss is applied to the two outputs. During training, we use the unperturbed graph for both inputs ($k = 0$). The positive distance $\|z_i - z'_i\|_2$ is therefore zero, and the loss reduces to an intra-graph node repulsion objective:
\[
\mathcal{L} = \frac{1}{n}\sum_{i=1}^{n} \max\bigl(0,\; m - \|z_i - z_{j_i}\|_2\bigr),
\]
where, at each step, $j_i \neq i$ is a negative node sampled uniformly at random from the same graph. This encourages distinct nodes to be separated by at least the margin $m = 0.5$ in embedding space. Models are trained for $1{,}000$ steps, with one graph per step, using Adam (learning rate $5 \times 10^{-4}$) and gradient clipping at maximum norm $1.0$. Each (graph family, depth) configuration is trained with 5 random seeds.

\subsection{Additional results on node alignment}
\label{appx:more_exp_results}
\begin{figure}[h]
    \centering
    \begin{subfigure}[b]{1\textwidth}
    \includegraphics[width=0.24\linewidth]{fig/margin_GIN_BA.pdf}
    \includegraphics[width=0.24\linewidth]{fig/acc_GIN_BA.pdf}
    \includegraphics[width=0.24\linewidth]{fig/margin_GCN_BA.pdf}
    \includegraphics[width=0.24\linewidth]{fig/acc_GCN_BA.pdf}
    \caption{Barab\'asi--Albert graph}
    \label{fig:BA}
    \end{subfigure}
    
    \begin{subfigure}[b]{\textwidth}
     \includegraphics[width=0.24\linewidth]{fig/margin_GIN_ER.pdf}
    \includegraphics[width=0.24\linewidth]{fig/acc_GIN_ER.pdf}
    \includegraphics[width=0.24\linewidth]{fig/margin_GCN_ER.pdf}
    \includegraphics[width=0.24\linewidth]{fig/acc_GCN_ER.pdf}
    \caption{Erd\H{o}s--R\'enyi graph}
    \label{fig:ER_appx}
    \end{subfigure}

    \begin{subfigure}[b]{\textwidth}
     \includegraphics[width=0.24\linewidth]{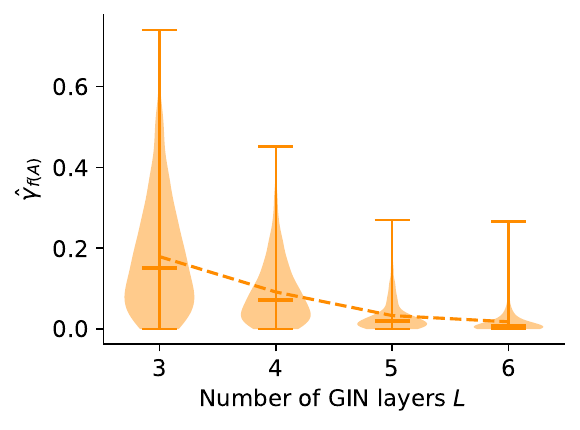}
    \includegraphics[width=0.24\linewidth]{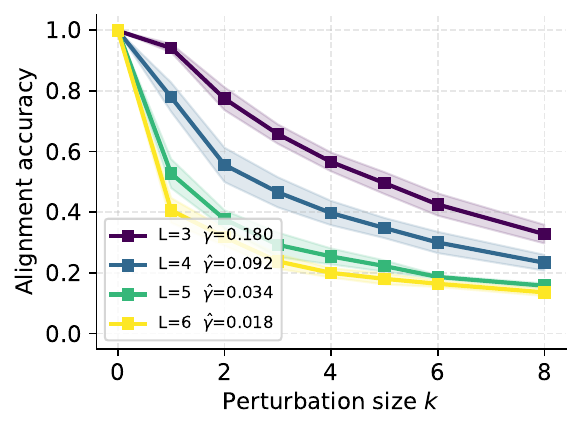}
    \includegraphics[width=0.24\linewidth]{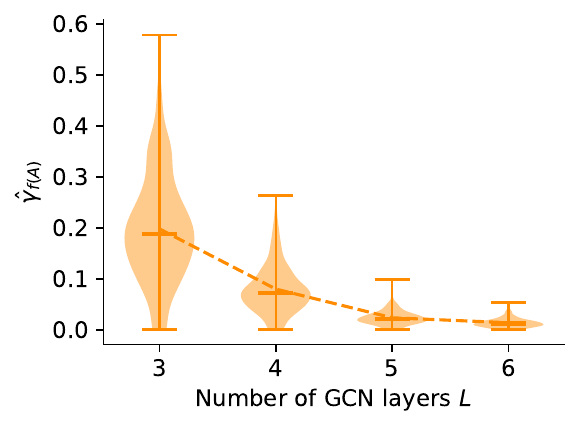}
    \includegraphics[width=0.24\linewidth]{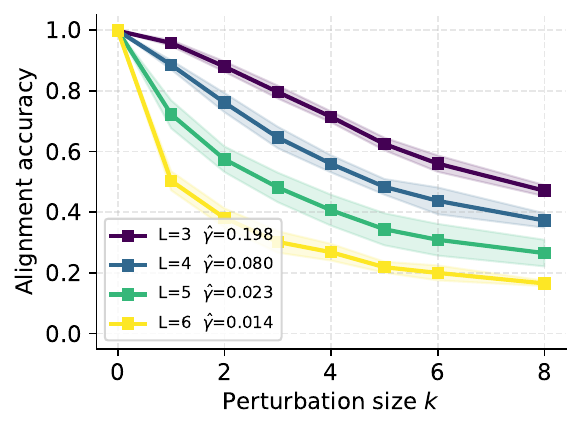}
    \caption{Stochastic block model graph}
    \label{fig:SBM}
    
    \end{subfigure}
    \begin{subfigure}[b]{\textwidth}
     \includegraphics[width=0.24\linewidth]{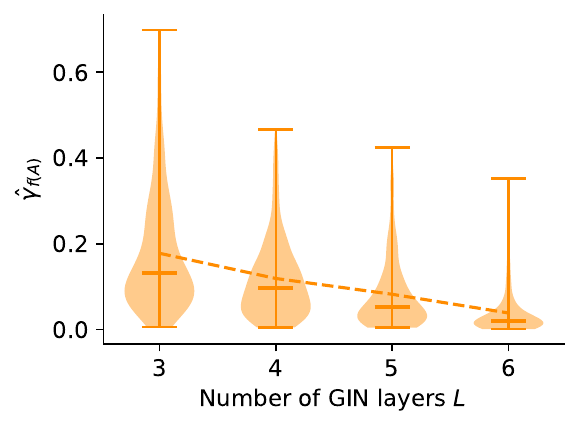}
    \includegraphics[width=0.24\linewidth]{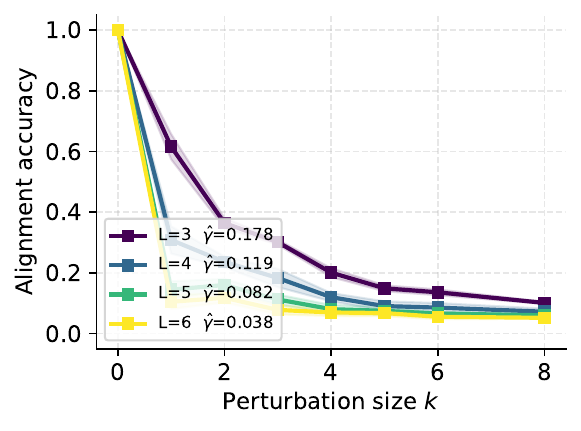}
    \includegraphics[width=0.24\linewidth]{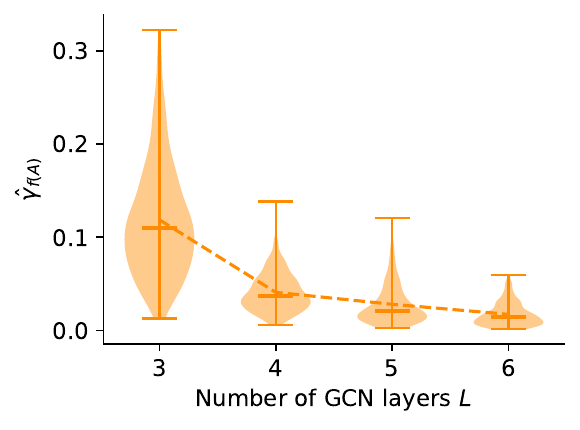}
    \includegraphics[width=0.24\linewidth]{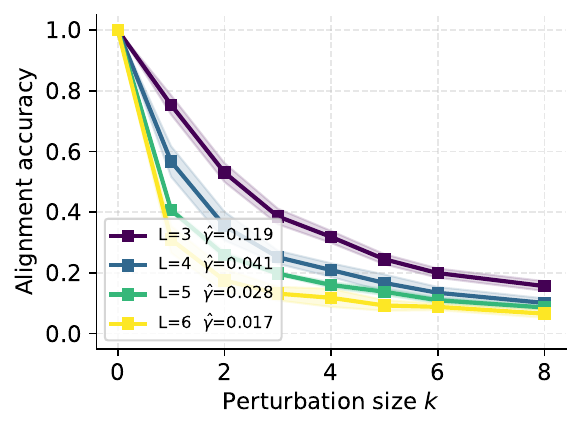}
    \caption{Watts - Strogat graphs}
    \label{fig:WS}
    \end{subfigure}

    \begin{subfigure}[b]{\textwidth}
     \includegraphics[width=0.24\linewidth]{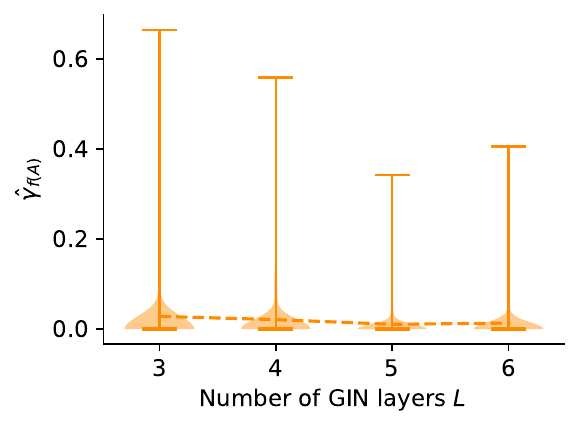}
    \includegraphics[width=0.24\linewidth]{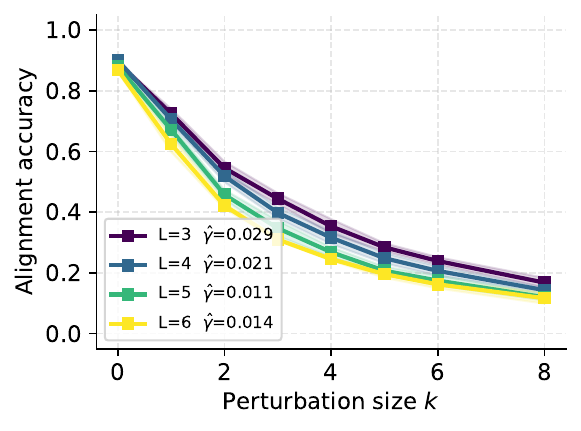}
    \includegraphics[width=0.24\linewidth]{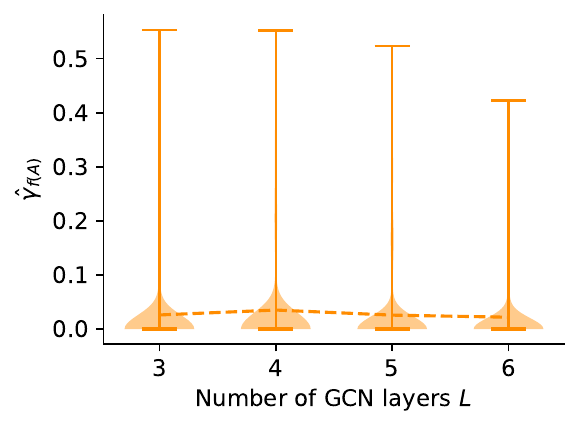}
    \includegraphics[width=0.24\linewidth]{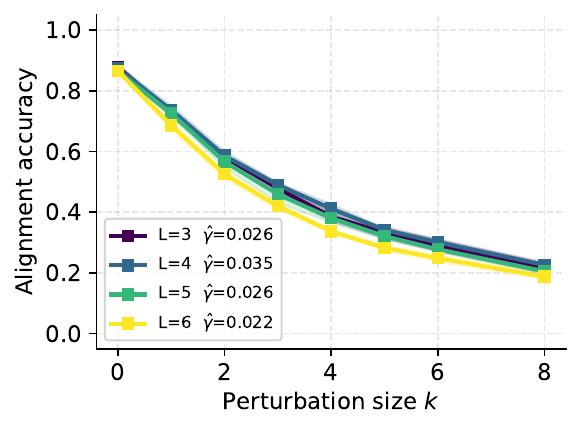}
    \caption{ENZYMES graph}
    \label{fig:ENZYMES_appx}
    \end{subfigure}
    \caption{Graph alignment under edge perturbation with GIN (1st\&2nd column) and GCN (3rd\&4th column). }
    \label{fig:node_align_appx}
\end{figure}

\subsection{Graph-pair classification: dataset and training scheme}
\label{appx:graph_pair}
\paragraph{Graph pair construction.}
\label{app:graphs}
Synthetic graphs are sampled from the Erd\H{o}s--R\'{e}nyi model
$\mathcal{G}(n,p)$ with $n=30$ nodes and edge probability $p=0.3$.
Each training and test sample is a {pair} of graphs assigned one of
three labels:
\begin{itemize}
  \item \textbf{Isomorphic} (label 0): a uniformly random node permutation
        $\pi$ is applied to the same base graph, yielding $(G, \pi(G))$.
  \item \textbf{Noisy-isomorphic} (label 1): $k$ edges are flipped uniformly
        at random in the base graph, yielding $(G, G')$, where
        $k \in \{1,2,3\}$.
  \item \textbf{Irrelevant} (label 2): two independently sampled ER graphs.
\end{itemize}
Examples of the three class can be found in Figure~\ref{fig:examples_random_G}. Note that here we use small random structural perturbations as a practical proxy for generating noisy isomorphic graphs due to the computation infeasibility in exact verification.

\paragraph{Dataset sizes.}
The training set contains $1{,}000$ pairs per class ($3{,}000$ total).
The test set contains $200$ pairs per class ($600$ total).
For the perturbation sweep, a separate held-out set of $200$ noisy-isomorphic
pairs is constructed for each $k \in \{1,2,3\}$.
All splits use disjoint random seeds.

\paragraph{GIN encoder.}
Node embeddings are produced by a $L$-layer Graph Isomorphism Network
\citep{xu2018powerful}.
% Each layer applies
% \[
%   \mathbf{x}_i^{(\ell)} = \mathrm{BN}\!\left(
%     \mathrm{MLP}^{(\ell)}\!\left(
%       (1+\varepsilon^{(\ell)})\,\mathbf{x}_i^{(\ell-1)}
%       + \sum_{j \in \mathcal{N}(i)} \mathbf{x}_j^{(\ell-1)}
%     \right)
%   \right),
% \]
% where $\mathrm{BN}$ is batch normalisation and each $\mathrm{MLP}^{(\ell)}$
% is a two-layer ReLU network.
The input is an all one vector; hidden layers have dimension $64$; the output
dimension is $d=32$.
Final node embeddings are $\ell_2$-normalised onto the unit hypersphere.

\paragraph{Sort readout.}
A graph-level vector is obtained via the sort readout:
\[
  S_z(X;\,\mathbf{a},\mathbf{b})
  = \mathbf{b}\cdot\mathrm{sort}_{\mathrm{col}}\!\left(
      \mathbf{a} \odot \rho_z(X)
    \right),
\]
where $X \in \mathbb{R}^{n \times d}$ is the node-embedding matrix, $\rho_z : \mathbb{R}^d \to \mathbb{R}^d$ is a learnable linear map, $\mathbf{a} \in \mathbb{R}^d$ is a learnable scale vector, $\mathrm{sort}_{\mathrm{col}}$ sorts each feature column independently in ascending order (producing a permutation-invariant matrix), and $\mathbf{b}: \mathbb{R}^{n \times d} \to \mathbb{R}^{64}$ is a linear projection.
The output is a graph-level representation $\mathbf{g} \in \mathbb{R}^{64}$.

% \paragraph{Classifier.}
% Given graph representations $\mathbf{g}_1, \mathbf{g}_2 \in \mathbb{R}^{64}$,
% the symmetric pair feature
% \[
%   \mathbf{h} = \bigl[|\mathbf{g}_1 - \mathbf{g}_2|,\;
%                       \mathbf{g}_1 \odot \mathbf{g}_2\bigr]
%                \in \mathbb{R}^{128}
% \]
% is passed through a three-layer MLP:
% $128 \xrightarrow{\mathrm{ReLU}} 64 \xrightarrow{\mathrm{Drop}(0.3)} 32
% \xrightarrow{\mathrm{ReLU}} 3$.
% Cross-entropy loss is used for all classification objectives.

%─────────────────────────────────────────────────────────────────────────────
\paragraph{Training schemes.}
All components, GIN encoder, sort readout, and MLP classifier, are trained
jointly from random initialisation with cross-entropy loss on graph-pair labels.
% Optimiser: Adam ($\mathrm{lr}=10^{-3}$, weight decay $10^{-4}$),
% cosine annealing, $2{,}000$ steps, batch size $64$.
% PyG graph batching is used to process all 64 pairs in a single GIN forward
% pass per step.

\subsection{Additional results on graph pair classification}
\label{appx:exp_graph}
\begin{figure}[tph]
    \centering
    \begin{subfigure}[b]{\textwidth}
    \centering
        \includegraphics[width=0.22\linewidth]{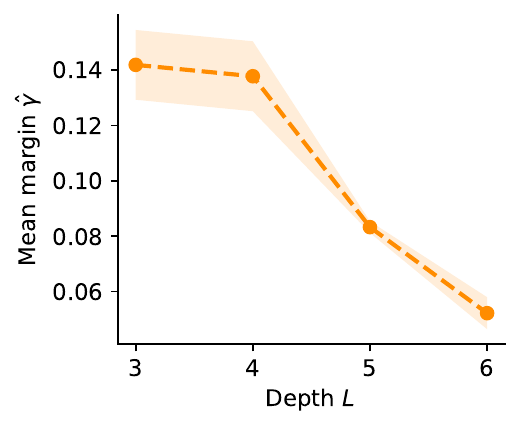}
        \includegraphics[width=0.77\linewidth]{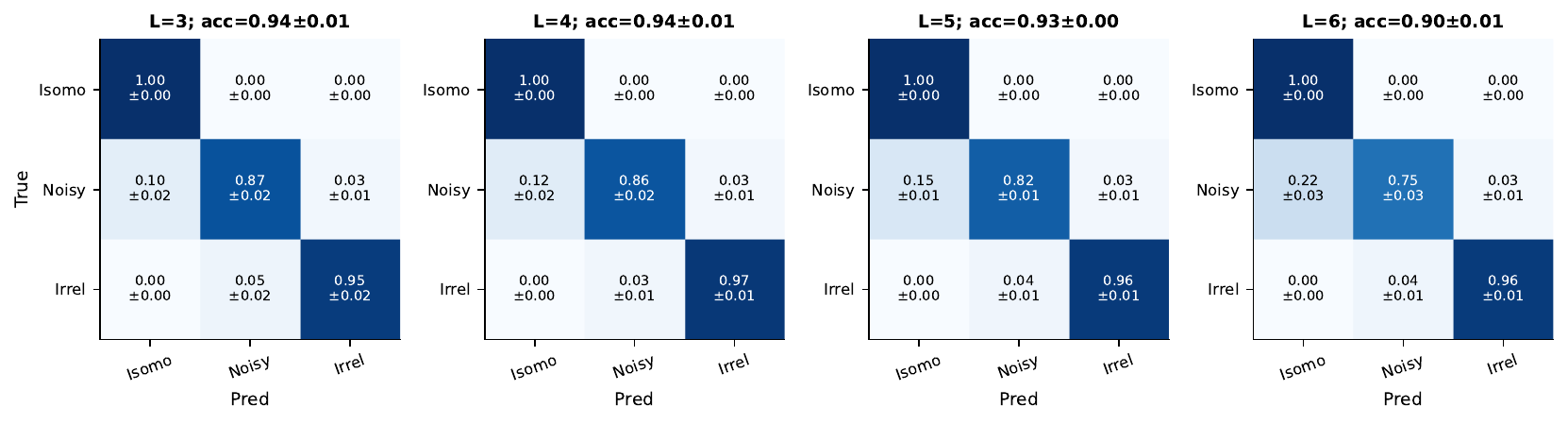}
    \caption{GCN on  Erd\H{o}s--R\'enyi  graph pair classification.}
    \end{subfigure}

    \begin{subfigure}[b]{\textwidth}
    \centering
        \includegraphics[width=0.22\linewidth]{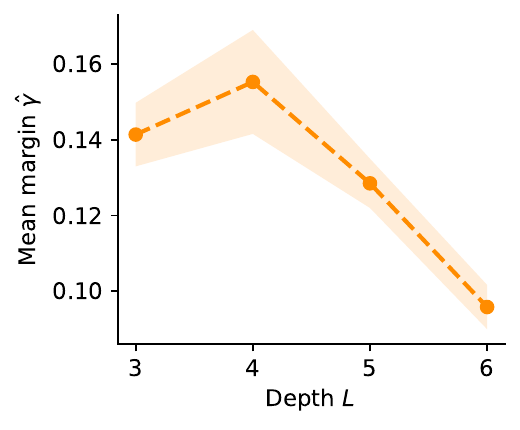}
        \includegraphics[width=0.77\linewidth]{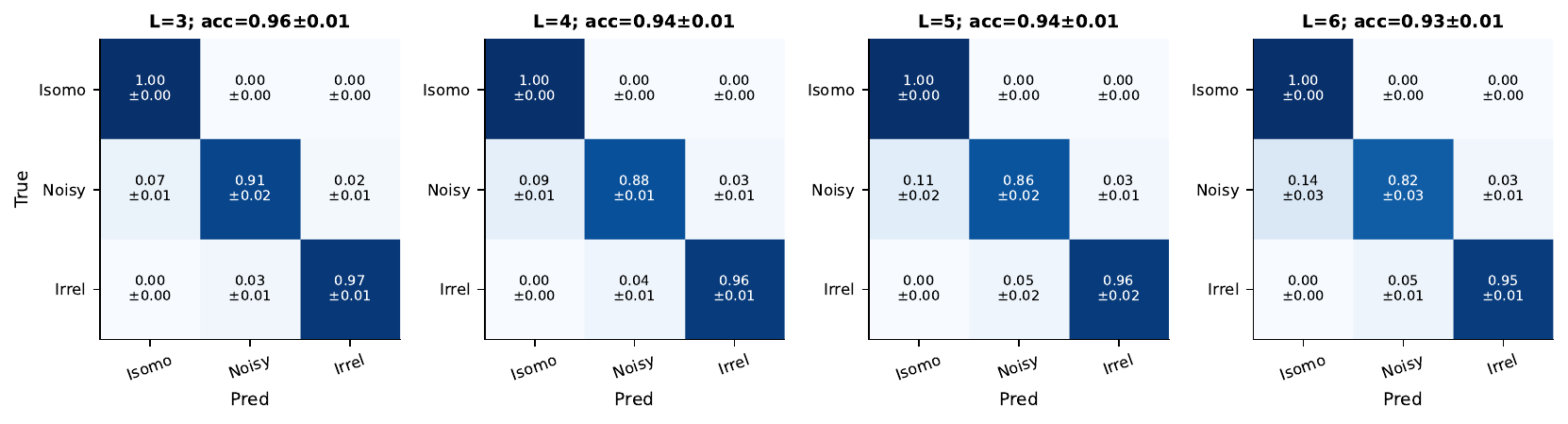}
    \caption{GCN on  Barab\'asi--Albert  graph pair classification.}
    \end{subfigure}
    
    \begin{subfigure}[b]{\textwidth}
    \centering
        \includegraphics[width=0.22\linewidth]{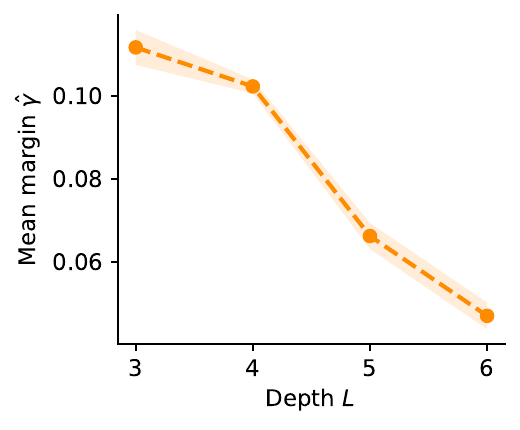}
        \includegraphics[width=0.77\linewidth]{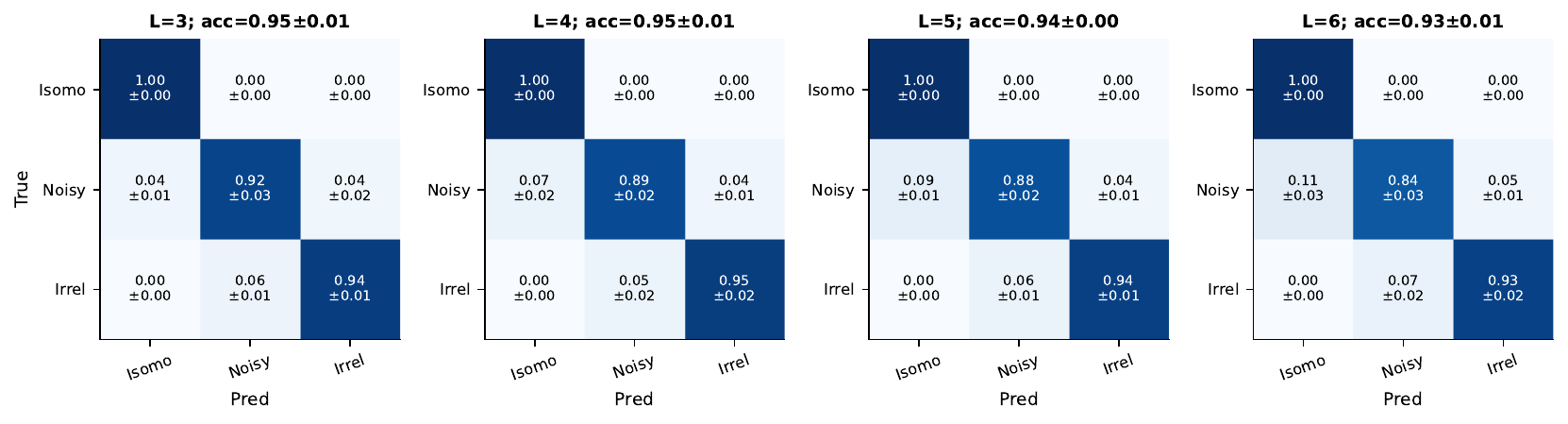}
    \caption{GCN on stochastic block model  graph pair classification.}
    \end{subfigure}

    \begin{subfigure}[b]{\textwidth}
    \centering
        \includegraphics[width=0.22\linewidth]{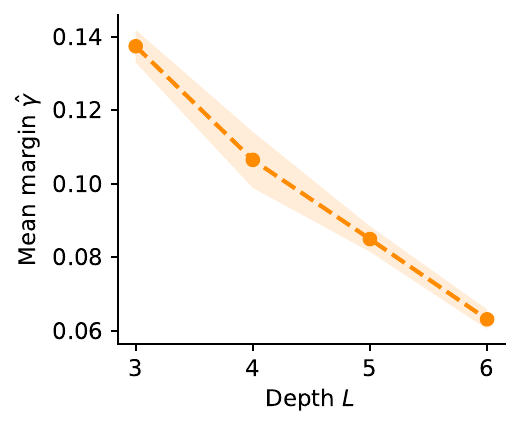}
        \includegraphics[width=0.77\linewidth]{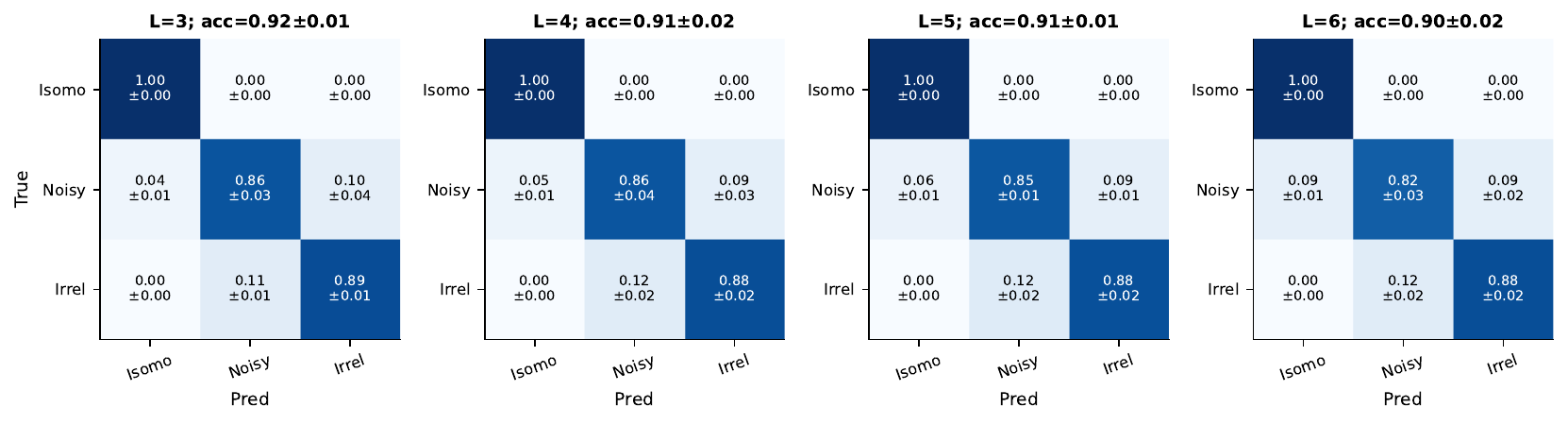}
    \caption{GCN on Watts -- Strogatz  graph pair classification.}
    \end{subfigure}

    \begin{subfigure}[b]{\textwidth}
    \centering
        \includegraphics[width=0.22\linewidth]{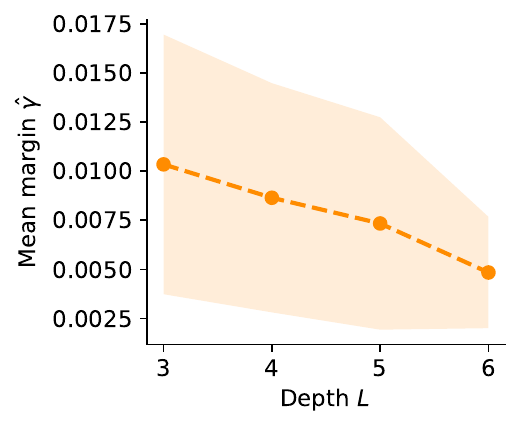}
        \includegraphics[width=0.77\linewidth]{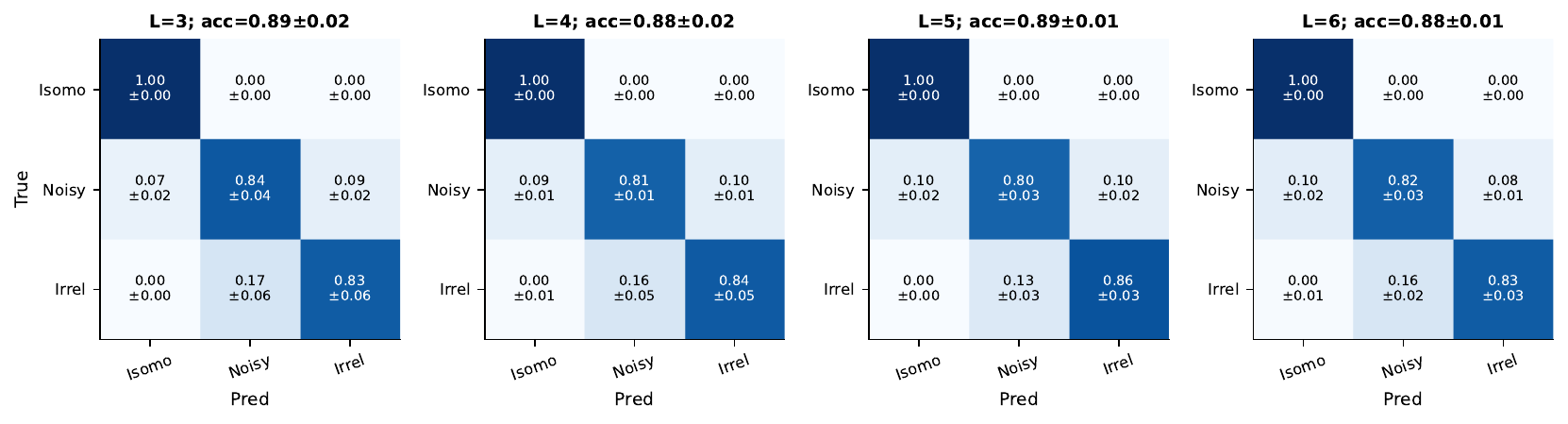}
    \caption{GCN on ENZYMES  graph pair classification.}
    \end{subfigure}
    \caption{Node margin and confusion matrices for graph-pair classification with GCN models on different graph datasets.}
\end{figure}

\begin{figure}[tph]
    \centering
    \begin{subfigure}[b]{\textwidth}
    \centering
        \includegraphics[width=0.22\linewidth]{fig/graph_margin_GIN_ER.pdf}
        \includegraphics[width=0.77\linewidth]{fig/GIN_ER.pdf}
    \caption{GIN for Erd\H{o}s--R\'enyi  graph pair classification}
    \end{subfigure}

    \begin{subfigure}[b]{\textwidth}
    \centering
        \includegraphics[width=0.22\linewidth]{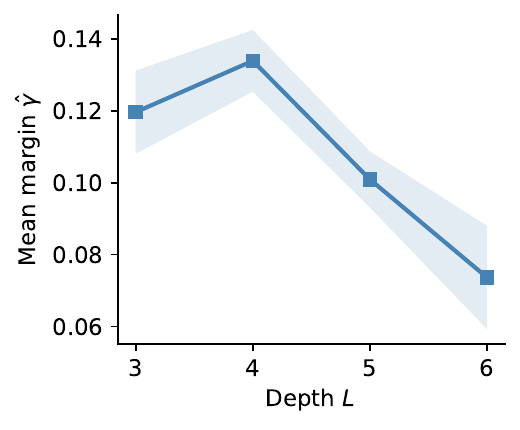}
        \includegraphics[width=0.77\linewidth]{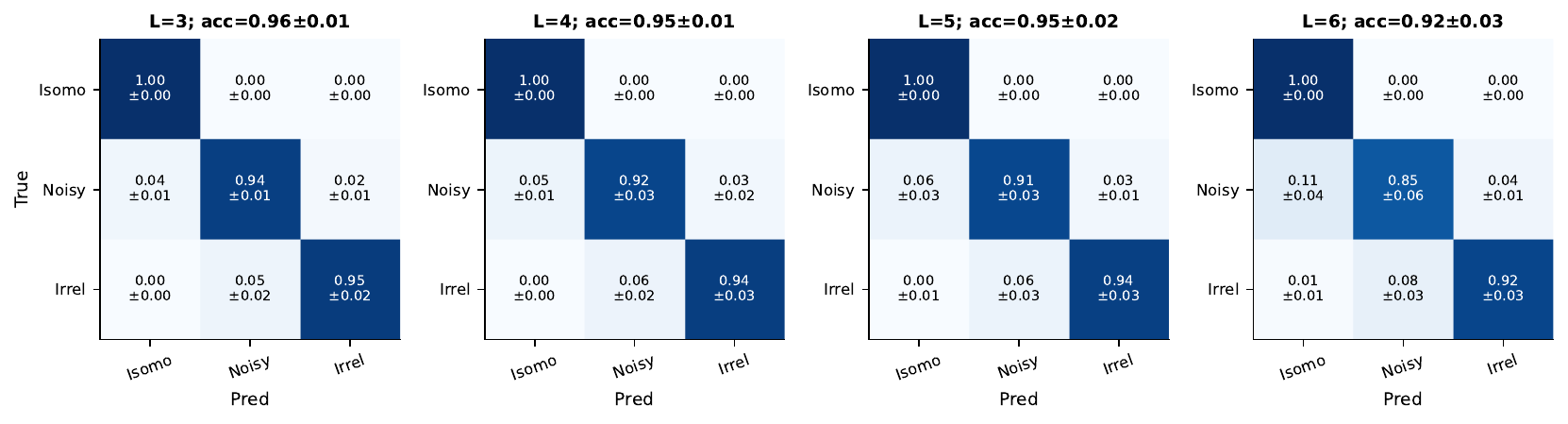}
    \caption{GIN for Barab\'asi--Albert  graph pair classification}
    \end{subfigure}

        \begin{subfigure}[b]{\textwidth}
    \centering
        \includegraphics[width=0.22\linewidth]{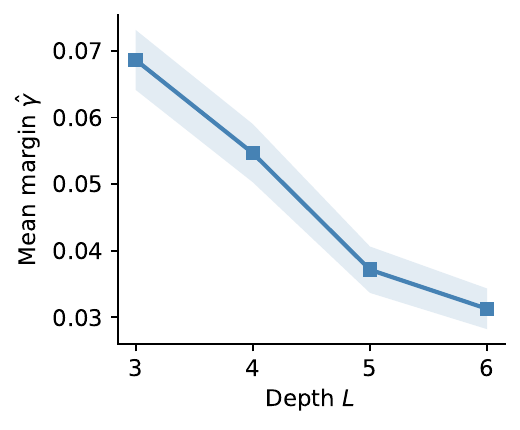}
        \includegraphics[width=0.77\linewidth]{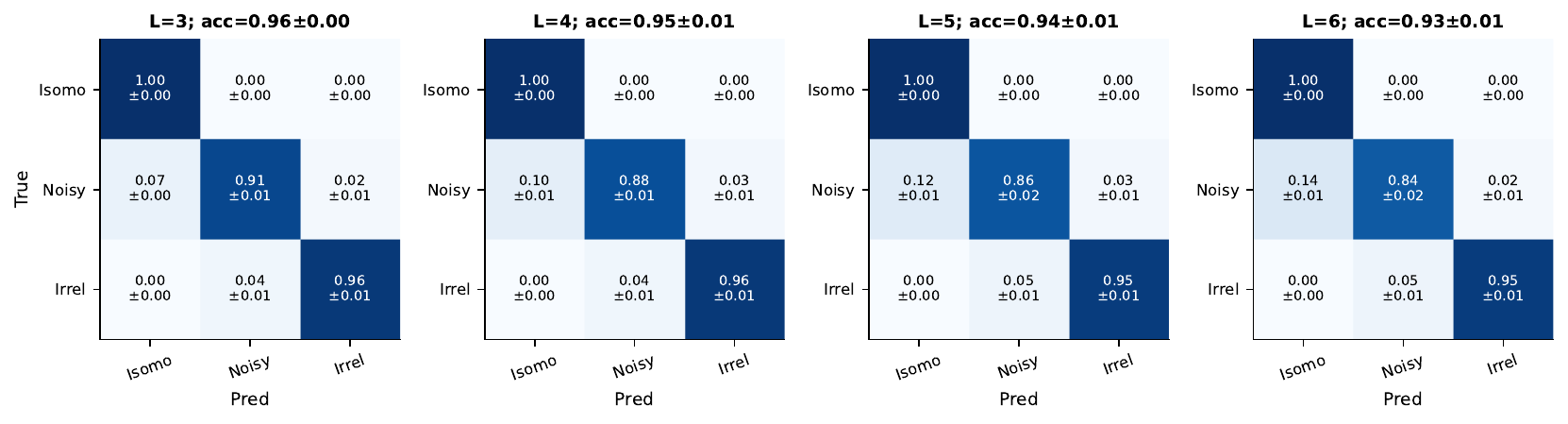}
    \caption{GIN for stochastic block model  graph pair classification}
    \end{subfigure}
    \begin{subfigure}[b]{\textwidth}
    \centering
        \includegraphics[width=0.22\linewidth]{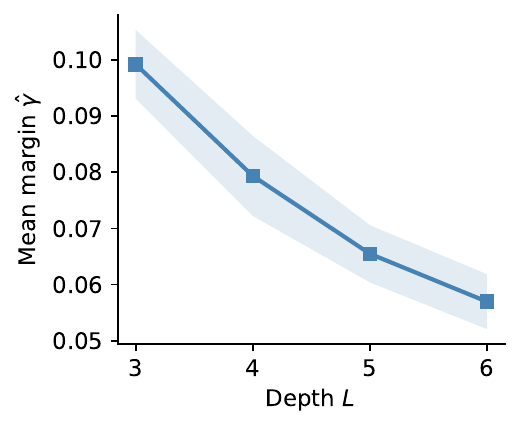}
        \includegraphics[width=0.77\linewidth]{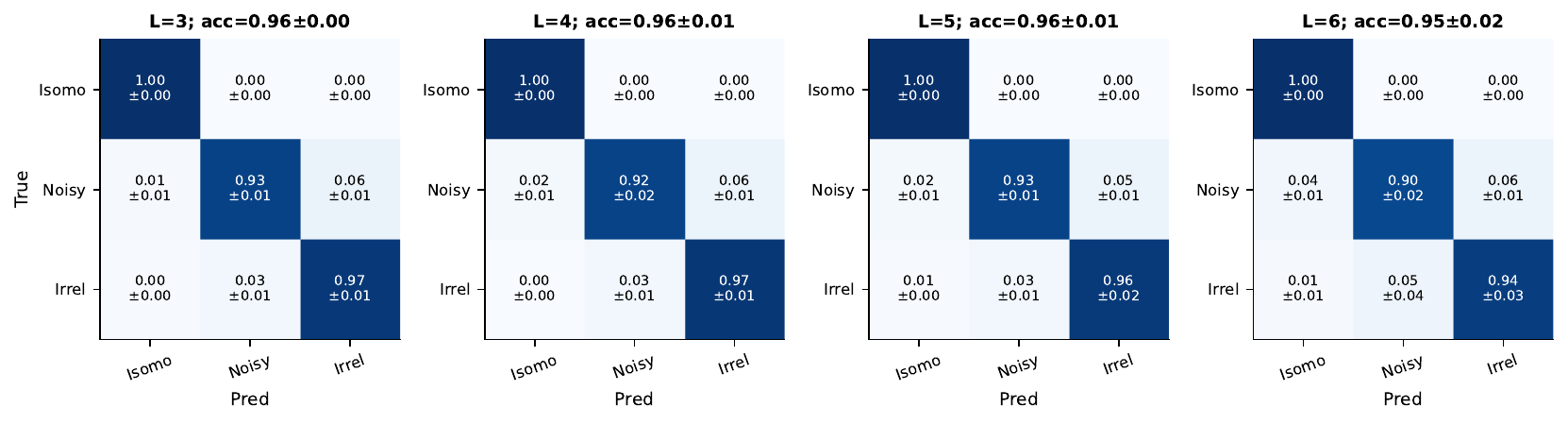}
    \caption{GIN on Watts -- Strogatz  graph pair classification.}
    \end{subfigure}

    \begin{subfigure}[b]{\textwidth}
    \centering
        \includegraphics[width=0.22\linewidth]{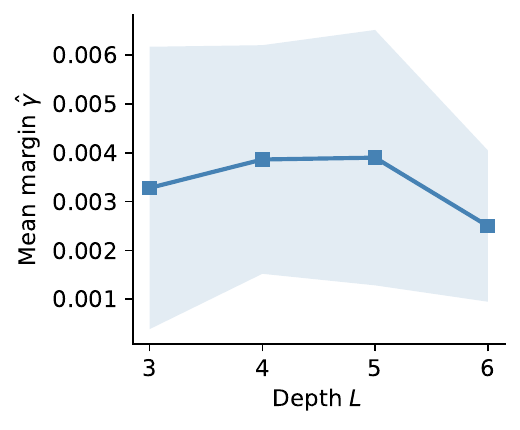}
        \includegraphics[width=0.77\linewidth]{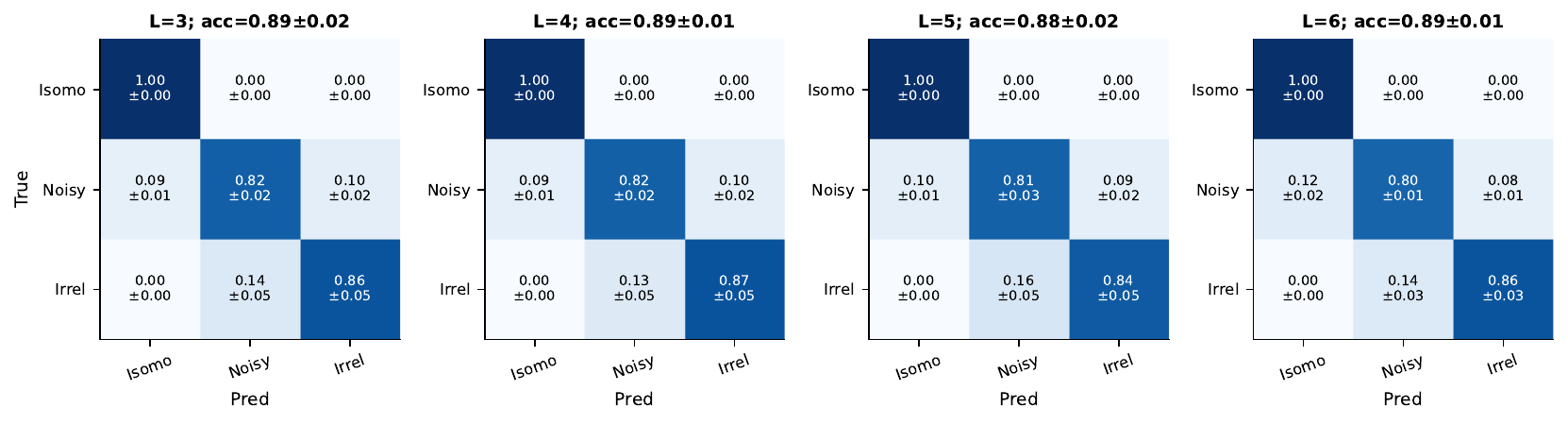}
    \caption{GIN on ENZYMES  graph pair classification.}
    \end{subfigure}
    
    \caption{Node margin and confusion matrices for graph-pair classification with GIN models on different graph datasets.}
\end{figure}

%%%%%%%%%%%%%%%%%%%%%%%%%%%%%%%%%%%%%%%%%%%%%%%%%%%%%%%%%%%%

% \newpage
% \input{checklist.tex}

\end{document}